\documentclass[10pt,twocolumn,letterpaper]{article}

\usepackage[pagenumbers]{cvpr}
\usepackage{graphicx}
\usepackage{booktabs}
\usepackage{colortbl}
\usepackage[table]{xcolor}
\usepackage{multirow}
\usepackage{etoolbox}
\usepackage{subcaption}

\newcommand{\modellogo}[1]{%
    \raisebox{-0.16\height}{%
        \ifstrequal{#1}{meta}{%
            \includegraphics[height=0.8em,keepaspectratio]{sec/fig/logo/#1.pdf}%
        }{%
            \includegraphics[height=1.12em,keepaspectratio]{sec/fig/logo/#1.pdf}%
        }%
    }%
    \hspace{0.35em}%
}

\definecolor{cvprblue}{rgb}{0.21,0.49,0.74}
\usepackage[breaklinks,colorlinks,allcolors=cvprblue]{hyperref}

\def\confName{CVPR}
\def\confYear{2027}

\title{CLUE-ReID: Benchmarking Investigative Person Re-Identification with \\Agentic Deep Search}

\author{Yutong Yang$^{1}$ \quad Wenxuan Wang$^{1}$ \quad Shuo Liu$^{1}$ \quad
Peng Hu$^{2}$ \quad Mouxing Yang$^{1}$ \quad Xi Peng$^{2,3}$\\
$^{1}$ College of Computer Science, Sichuan University\\
$^{2}$ School of Artificial Intelligence, Sichuan University\\
$^{3}$ National Key Laboratory of Fundamental Algorithms and Models for Engineering Simulation}

\begin{document}
\maketitle
\addtocontents{toc}{\protect\setcounter{tocdepth}{-1}}
\begin{abstract}
Person Re-Identification (ReID) plays a vital role in intelligent surveillance by matching individuals across non-overlapping cameras.
However, existing paradigms typically assume that targets can be directly specified via visual descriptions or progressively clarified through user interactions, leaving real-world investigations involving indirectly specified individuals largely unexplored.
To bridge this gap, we formulate \textbf{Investigative ReID}, a new task paradigm aiming to identify and spatiotemporally localize targets from indirect clues (e.g., associated individuals, activities, or events) across multi-camera videos.
Clearly, this task goes beyond direct visual matching, requiring \textit{agentic deep search} to autonomously explore vast footage, link fragmented clues, and reason over interpersonal interactions.
For systematic evaluation, we construct \textbf{CLUE-ReID}, a dedicated benchmark spanning three representative scenarios: \textit{Observation Integration}, \textit{Association Tracing}, and \textit{Event Backtracking}.
To ensure search efficiency and contextual fidelity during long-horizon deep search, we further propose a simple yet effective execution environment, termed \textbf{Traceable Visual Harness (TVH)}.
In brief, TVH equips Multimodal Large Language Models (MLLMs) with a hierarchical visual index, an agent toolset, and visual memory for traceable evidence retention.
Extensive evaluations on CLUE-ReID demonstrate that both ReID-oriented models and frontier MLLM agents fall short, underscoring a substantial capability gap in performing Investigative ReID.
The code and benchmark will be released upon acceptance.
\end{abstract}

\section{Introduction}
\label{sec:intro}

\begin{figure}[t]
    \centering
    \includegraphics[width=0.83\linewidth]{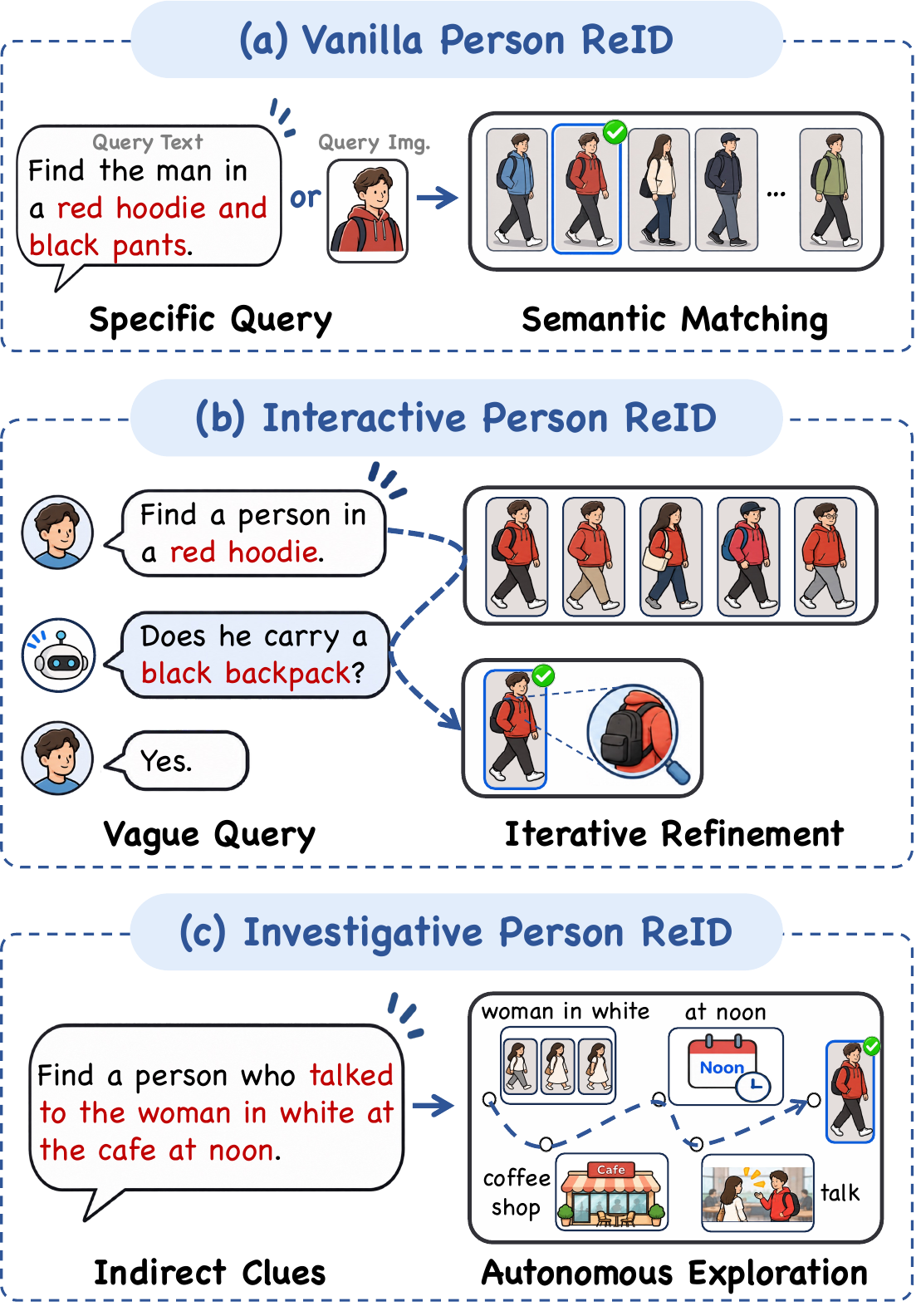}
    \caption{\textbf{Comparison of different person ReID paradigms.}
    (a) \textbf{Vanilla Person ReID} identifies individuals through semantic matching based on specific queries.
    (b) \textbf{Interactive Person ReID} iteratively refines vague target descriptions through human-agent interactions.
    (c) \textbf{Investigative Person ReID} identifies unknown individuals through indirect clues, requiring autonomous exploration and association of scattered visual observations.}
    \label{fig:reid_paradigms}
\end{figure}

Person Re-Identification (ReID) has been extensively studied to identify individuals across surveillance cameras, supporting person search in extensive video recordings~\cite{zheng2015scalable,li2017personsearch}.
However, real-world person investigations often involve more than matching a specified target.
Investigators must navigate surveillance recordings across different locations and times, discover relevant clues, and determine subsequent search directions, making manual investigation laborious and time-consuming.
Recent advances in Large Language Models (LLMs) have enabled autonomous agents to perform complex tasks involving multi-step reasoning, tool use, and deep search~\cite{yao2023react,du2025deepresearchbench}.
These capabilities offer new opportunities for agentic person ReID, allowing agents to autonomously explore surveillance recordings and progressively investigate unknown individuals.

Although recent studies have introduced agents into person ReID~\cite{lu2025llavareid,niu2025chatreid,kim2026argos}, existing paradigms remain largely centered on target-oriented retrieval.
As illustrated in Fig.~\ref{fig:reid_paradigms}, i) \textit{Vanilla Person ReID} directly identifies individuals through semantic matching based on specific image or text queries; ii) \textit{Interactive Person ReID} progressively refines vague target descriptions through human-agent interactions.
Both paradigms rely on target-oriented information to guide person identification.
However, real-world investigations may begin with only indirect clues, such as identifying an unknown individual who spoke with a woman in white at a cafe around noon (Fig.~\ref{fig:reid_paradigms}(c)).
To identify this individual, an agent must first locate the relevant interaction and then associate scattered observations to determine the target identity.
Such investigations require autonomous exploration and multi-step reasoning beyond conventional target matching, which remain insufficiently evaluated by existing ReID benchmarks.

To address this limitation, we introduce \textit{Investigative ReID}, a new task paradigm for evaluating the person-oriented deep search capabilities of MLLM agents in multi-camera surveillance videos.
To evaluate this new paradigm, we construct \textbf{CLUE-ReID}, a benchmark covering three investigative task types with carefully constructed queries and human-verified annotations.
Constructing such tasks requires reliable associations among person identities, visual observations, and interaction events.
To this end, we develop an identity-anchored annotation pipeline to establish consistent identities and annotate their observations and interactions across surveillance recordings.
Based on these annotations, we further construct a spatiotemporal reasoning graph to generate diverse investigative queries, followed by verification to ensure reliable ground-truth annotations.

Investigative ReID requires agents to autonomously explore extensive surveillance recordings, where relevant clues may be scattered across different videos, individuals, and events.
However, exhaustively inspecting surveillance videos is impractical, while relying solely on pre-extracted person information may overlook contextual clues essential for understanding activities and interactions.
To address these challenges, we develop a \textbf{Traceable Visual Harness (TVH)} that organizes surveillance recordings through hierarchical visual indexing while preserving direct access to their original visual content.
Built upon this index, an agent toolset enables agents to navigate the surveillance environment, retrieve relevant scenes and individuals, and inspect candidate observations in detail, flexibly moving between broad exploration and focused verification as new clues emerge.
As investigations progress across multiple observations, TVH further supports long-term clue management through an evidence archive for on-demand visual recall and agent-maintained working notes for tracking and revising earlier findings.

Extensive experiments on \textbf{CLUE-ReID} reveal substantial challenges for existing approaches to investigative person search.
Specifically, direct retrieval methods achieve extremely low accuracy in identifying target occurrences, while even the strongest MLLM agent, GPT-6.1 Sol, achieves a success rate of only 63\%, with the remaining agents reaching at most 41\%.
Beyond overall performance, different MLLM agents exhibit distinct investigative behaviors, reflecting substantial differences in how they explore visual observations, pursue relevant clues, and make decisions.
Notably, even the strongest agent frequently fails to identify the correct targets despite having inspected the relevant videos, exposing a persistent weakness in fine-grained visual discrimination during autonomous investigation.

In summary, the main contributions of this work are as follows.
\begin{itemize}
    \item We introduce \textbf{Investigative ReID}, a new agentic person ReID paradigm that shifts the focus from matching specified targets to autonomously discovering unknown individuals through indirect clues.
    To evaluate this new paradigm, we construct \textbf{CLUE-ReID}, a benchmark covering three investigative task types with carefully constructed queries and human-verified ground-truth annotations.

    \item We develop a \textbf{Traceable Visual Harness (TVH)} to support autonomous investigation over large-scale surveillance recordings.
    By integrating hierarchical visual indexing, an agent toolset, and visual memory, TVH enables agents to flexibly discover, inspect, and revisit visual clues throughout long-horizon investigations.

    \item Extensive experiments on \textbf{CLUE-ReID} benchmark the investigative capabilities of representative MLLM agents, revealing distinct investigation behaviors and persistent limitations in autonomous search.
\end{itemize}

\section{Related Work}
\label{sec:related_work}

In this section, we briefly review three research topics closely related to our work, including agentic person re-identification, deep search, and thinking with videos.

\subsection{Agentic Person Re-Identification}

Recent advances in Large Language Models (LLMs) have facilitated the development of agentic person ReID, which incorporates multi-turn interactions and iterative reasoning into person search.
According to how agents facilitate the search process, existing approaches could be broadly divided into two categories:
i) interaction-driven methods~\cite{lu2025llavareid,niu2025chatreid}, which actively acquire additional target information through human-agent interactions to progressively refine vague descriptions.
For instance, LLaVA-ReID~\cite{lu2025llavareid} generates discriminative questions based on candidate images and dialogue history to obtain more precise target descriptions;
ii) reasoning-driven methods~\cite{zhang2026thinking,luo2026autoreid}, which leverage explicit visual reasoning to analyze identity-discriminative attributes and verify candidate identities.
For instance, Auto-ReID~\cite{luo2026autoreid} adopts a Think-and-Refine paradigm to progressively improve retrieval through candidate analysis and corrective feedback.

The major differences between existing agentic person ReID methods and our work are two-fold.
On the one hand, existing approaches primarily focus on target-oriented retrieval, where target information is provided in advance or progressively refined through human-agent interactions.
In contrast, we introduce Investigative ReID, a new task paradigm that requires agents to autonomously identify unknown targets from indirect clues.
On the other hand, existing approaches typically rely on cropped person images from predefined galleries~\cite{lu2025llavareid,luo2026autoreid} or pre-extracted textual information~\cite{kim2026argos}, rather than directly exploring original surveillance recordings.
Among them, ARGOS~\cite{kim2026argos} is most relevant to our work, as it combines witness interactions with spatiotemporal reasoning for multi-camera person search.
However, its reasoning is conducted within a preconstructed text-based environment built upon annotated person attributes and camera topology, without directly accessing the original surveillance videos.
In contrast, CLUE-ReID requires agents to conduct deep search across long-horizon surveillance recordings, autonomously discovering and associating indirect visual clues to identify and localize the target.

\subsection{Deep Search}

Deep search has emerged as a promising paradigm for solving complex information-seeking tasks through autonomous exploration and multi-step reasoning.
According to the types of information explored, existing approaches could be broadly divided into two categories:
i) text-centric methods~\cite{jin2025searchr1,zheng2025deepresearcher}, which employ search engines and web browsing tools to autonomously retrieve, analyze, and synthesize information from textual sources;
ii) multimodal methods~\cite{yao2026mmdeepresearch,huang2026visiondeepresearch,gao2026videosearcher, disbench}, which extend autonomous search to visual content (\textit{e.g.}, images and videos) through multimodal retrieval and cross-modal reasoning.

Among existing multimodal deep search studies, DISBench~\cite{disbench} is most relevant to our work, as it enables agents to autonomously explore personal photo collections and retrieve images based on contextual information.
However, DISBench focuses on photo collections from individual users, whereas Investigative ReID involves long-horizon surveillance recordings capturing numerous individuals across multiple cameras.
Such investigations go beyond conventional information retrieval and synthesis, requiring fine-grained visual discrimination, interpersonal association, and spatiotemporal reasoning to connect observations across videos.
To evaluate these capabilities, we construct CLUE-ReID, a dedicated benchmark for identifying and localizing targets from indirect clues through agentic deep search.

\subsection{Thinking with Videos}

Inspired by the success of Thinking with Images~\cite{openai2025thinking}, Thinking with Videos has emerged as a promising paradigm for video reasoning, which enables Multimodal Large Language Models (MLLMs) to actively acquire task-relevant visual information from videos and incorporate the corresponding observations into the reasoning process.
According to how the active video observation capability is achieved, existing approaches could be broadly divided into two categories:
i) training-free methods~\cite{wang2024videoagent,li2026lenswalk,lin2026videoseek}, which coordinate pre-trained models and visual tools to iteratively inspect relevant video frames or segments without additional training;
ii) training-based methods~\cite{zhang2026vital,he2026framethinker,ding2026videozoomer,yang2026longvt,zeng2026videoo3}, which employ supervised fine-tuning and reinforcement learning to develop adaptive video observation and tool-calling capabilities.

Despite these advances, existing Thinking with Videos methods primarily focus on improving video understanding through active observation of a given video.
However, Investigative ReID requires agents to explore extensive surveillance recordings, where relevant clues are scattered across videos and their locations are unknown in advance.
Since exhaustively inspecting these recordings is impractical, agents need to identify relevant videos, associate scattered clues, and determine subsequent search directions.
To support such complex and long-horizon investigations, we develop the Traceable Visual Harness (TVH), an external visual reasoning environment that enables agents to flexibly explore surveillance recordings and manage accumulated visual information throughout the investigation process.

\section{Investigative ReID}
\label{sec:investigative_reid}

In this section, we introduce the Investigative ReID task and the construction of the corresponding CLUE-ReID benchmark.
We first formulate the task in Section~\ref{sec:task_formulation}.
Then, we describe the two-stage benchmark construction pipeline illustrated in Fig.~\ref{fig:benchmark_construction}, including identity-anchored data annotation (Section~\ref{sec:data_annotation}) and graph-grounded task construction (Section~\ref{sec:task_construction}).
Finally, we present the evaluation protocol in Section~\ref{sec:evaluation_protocol}.

\subsection{Task Formulation}
\label{sec:task_formulation}

\begin{figure}[t]
    \centering
    \includegraphics[width=0.9\linewidth]{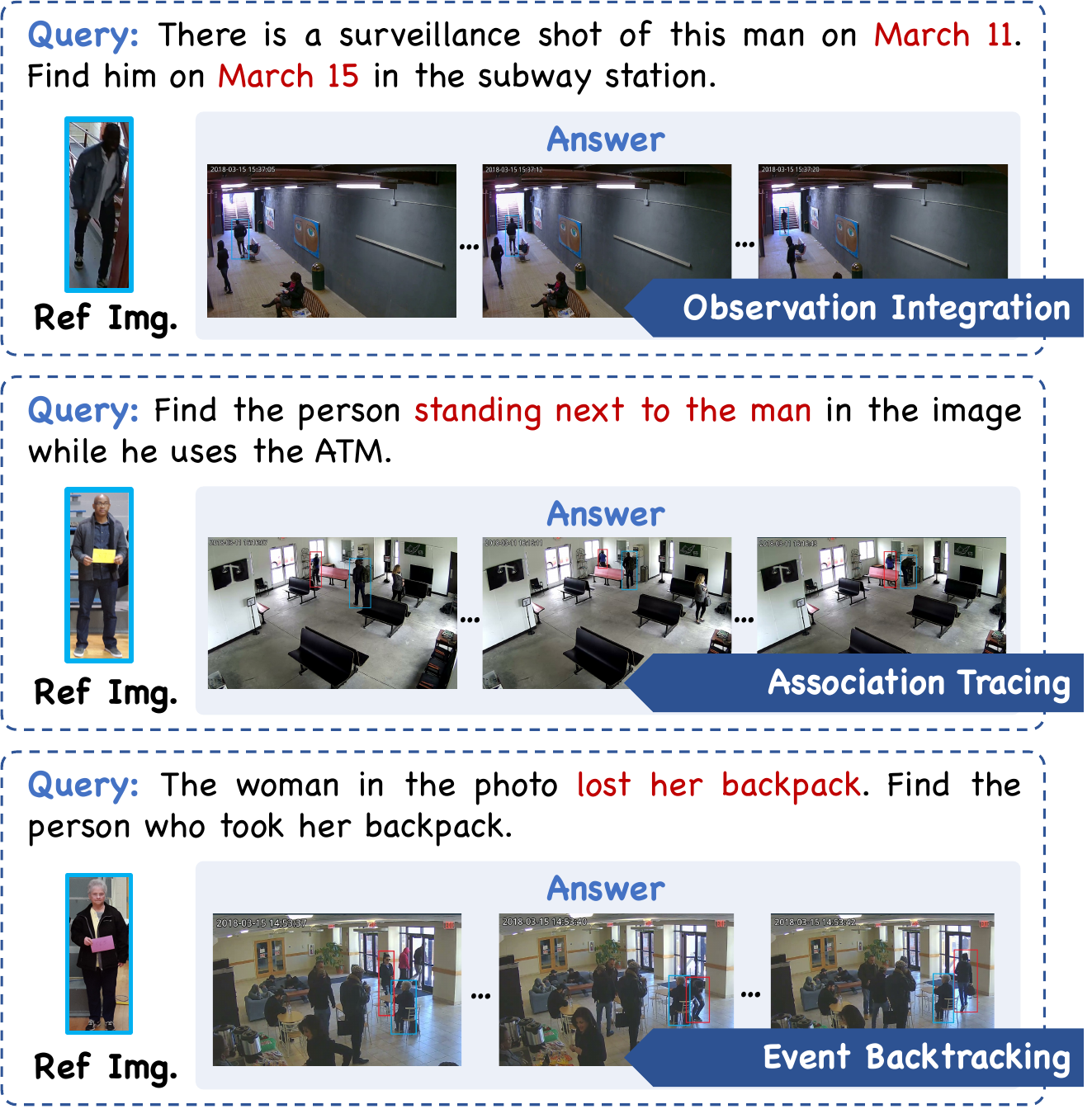}
    \caption{\textbf{Three investigative task types in Investigative ReID.}
    Unlike conventional ReID, identifying targets requires exploring and associating indirect clues rather than directly matching specified appearances.}
    \label{fig:task_taxonomy}
\end{figure}

Investigative ReID aims to identify and localize target individuals in multi-camera surveillance videos through indirect clues and autonomous exploration.
Let $\mathcal{V}=\{V_c\}_{c=1}^{C}$ denote a surveillance video archive captured by $C$ cameras, and $q$ denote an investigative query containing textual clues and optional reference images.
Unlike conventional ReID, where queries provide target-oriented information for visual matching, Investigative ReID requires agents to autonomously explore $\mathcal{V}$ and associate scattered visual observations to discover the target.
Formally, the objective is to produce
\begin{equation}
    \hat{y} = \mathcal{A}(q, \mathcal{V})
    = (\hat{v}, \hat{f}, \hat{b}),
\end{equation}
where $\mathcal{A}$ denotes the evaluated agent, and $\hat{v}$, $\hat{f}$, and $\hat{b}$ represent the video ID, frame index, and bounding box of the localized target, respectively.

To cover diverse investigative needs in real-world scenarios, we consider three task types based on the nature of the initial clues, as illustrated in Fig.~\ref{fig:task_taxonomy}.
Specifically, i) \textit{Observation Integration} requires combining scattered observations of the same individual across different times, locations, or appearance states; ii) \textit{Association Tracing} requires identifying unknown targets by tracing interpersonal interactions with reference individuals; iii) \textit{Event Backtracking} requires reasoning backward from observed event outcomes to identify the individuals responsible.

\subsection{Identity-anchored Data Annotation}
\label{sec:data_annotation}

\begin{figure*}[!t]
    \centering
    \includegraphics[width=0.95\linewidth]{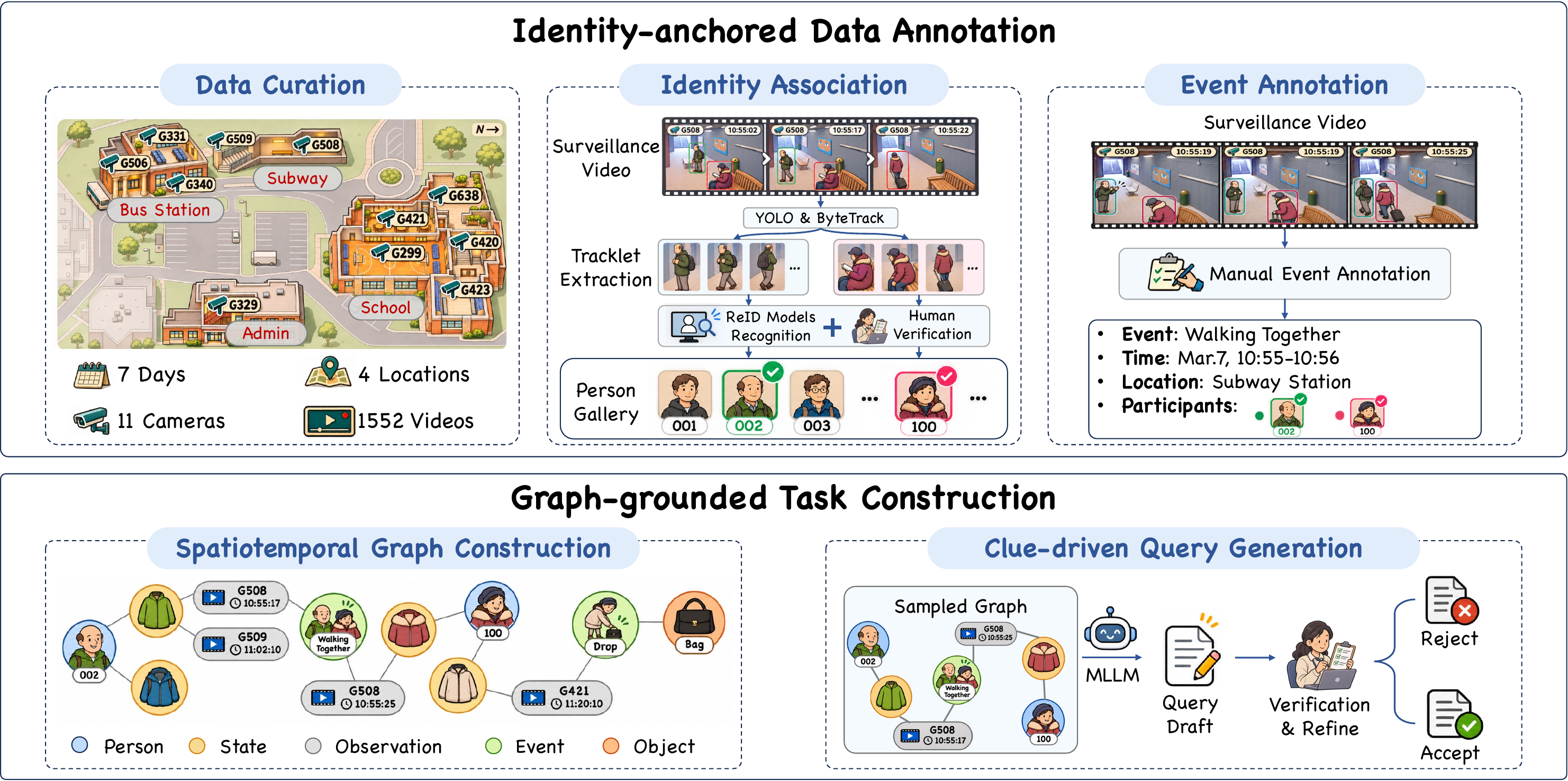}
    \caption{\textbf{Construction pipeline of CLUE-ReID.}
    The pipeline consists of two stages.
    i) \textbf{Identity-anchored Data Annotation} curates surveillance videos, establishes consistent person identities through ReID-assisted association and human verification, and annotates their activities and interactions.
    ii) \textbf{Graph-grounded Task Construction} organizes persons, appearance states, observations, events, and objects into a spatiotemporal reasoning graph.
    Subgraphs are then sampled to generate investigative queries using an MLLM, followed by human verification and refinement.}
    \label{fig:benchmark_construction}
\end{figure*}

To construct reliable investigative tasks for CLUE-ReID, we develop an identity-anchored annotation pipeline that combines automated processing with human verification.
As shown in Fig.~\ref{fig:benchmark_construction}, the pipeline consists of three stages, including data curation, identity association, and event annotation.

\subsubsection{Data Curation}

Constructing investigative tasks requires surveillance videos that capture recurring individuals across different times and viewpoints, along with diverse activities and interactions.
To this end, we adopt the Multiview Extended Video with Activities (MEVA) dataset~\cite{corona2021meva} for the following reasons.
First, MEVA provides over 9,300 hours of surveillance footage involving more than 100 recurring actors.
Second, it captures diverse activities across indoor and outdoor environments with overlapping and non-overlapping camera views.
Third, MEVA provides daily participant enrollment photographs, activity annotations, and camera metadata, facilitating subsequent identity association and event annotation.

To ensure reliable person observations and target localization, we exclude days with incomplete recordings and retain fixed-view RGB cameras with sufficiently discernible individuals.
We further remove distant views and redundant camera coverage to reduce potential identity ambiguities.
The resulting surveillance gallery comprises 1,552 videos spanning seven days, 11 cameras, and four locations, with the original spatiotemporal metadata preserved.
Detailed selection criteria and statistics are provided in the Supplementary Material.

\subsubsection{Identity Association}

Based on the curated videos, we associate observations of the same individual across different recordings to establish consistent identities across times and viewpoints.
To this end, we develop a human-in-the-loop annotation process.
Specifically, we first employ YOLO26~\cite{jocher2026yolo26} and ByteTrack~\cite{zhang2022bytetrack} to extract person tracklets from surveillance videos.
Since automatic tracking may produce fragmented or erroneous trajectories, annotators manually inspect and refine the extracted tracklets.
For cross-video identity association, we leverage the daily participant enrollment photographs provided by MEVA as a reference person gallery, which records individual identities under different clothing appearances.
For each refined tracklet, we select up to three representative person crops and employ two pretrained ReID models, SOLIDER Swin-Small~\cite{chen2023solider} and SapiensID~\cite{kim2025sapiensid}, to independently retrieve candidate identities.
Annotators then examine the retrieval results and reference photographs to verify and assign person identities.
The resulting annotations link person observations across videos while preserving their spatiotemporal information, providing a reliable basis for subsequent event annotation.

\subsubsection{Event Annotation}

While identity association establishes when and where each individual appears, investigative task construction further requires understanding their activities and interactions.
Although MEVA provides annotations for 37 activity categories, many task-relevant events remain unannotated, and the existing annotations do not explicitly associate event participants with their identities.
To address these limitations, we use the existing annotations as references and conduct fine-grained manual annotation to capture additional activities and interactions, such as drinking coffee, playing basketball, and walking together.
For each event, we record its category, time interval, location, and participating person identities, together with the involved objects when applicable.
These annotations establish verifiable relationships among individuals, activities, and spatiotemporal observations, providing structured information for subsequent task construction.

\subsection{Graph-grounded Task Construction}
\label{sec:task_construction}

Based on the identity-anchored annotations, we develop a graph-grounded pipeline to construct investigative tasks for CLUE-ReID.
As illustrated in Fig.~\ref{fig:benchmark_construction}, the pipeline involves spatiotemporal graph construction and clue-driven query generation, followed by verification to ensure task validity.

\subsubsection{Spatiotemporal Graph Construction}

To organize scattered clues and capture their relationships, we construct a spatiotemporal reasoning graph comprising five types of nodes:
i) \textit{Person} nodes represent unique individual identities;
ii) \textit{State} nodes represent different clothing-based appearance states of each individual;
iii) \textit{Observation} nodes represent continuous person tracklets within a video under a particular appearance state;
iv) \textit{Event} nodes represent activities and interactions occurring during these observations;
v) \textit{Object} nodes represent objects involved in the events.
Specifically, each Person can be associated with multiple States due to clothing changes, while each State connects to its corresponding Observations.
Events further link the observations of participating individuals and relevant objects, capturing the spatiotemporal and interpersonal relationships among scattered clues.

\subsubsection{Clue-driven Query Generation}

Based on the constructed graph, we adopt different subgraph sampling strategies to generate the three investigative task types.
Specifically,
i) for \textit{Observation Integration}, we sample scattered observations and appearance states of the same individual;
ii) for \textit{Association Tracing}, we sample interaction chains connecting different individuals;
iii) for \textit{Event Backtracking}, we sample event outcomes and their preceding activities to trace the individuals responsible.
The sampled subgraphs are then provided to an MLLM to generate natural-language investigative queries.
To identify potential ambiguities, we employ an MLLM to search the spatiotemporal graph for alternative cases that satisfy the generated query and determine whether multiple valid interpretations exist.
After that, human annotators examine the corresponding visual observations, verify identity associations, and refine the query descriptions, valid answer intervals, and target bounding boxes.
Through this process, we obtain investigative tasks with unambiguous target identities and verifiable visual clues.

\subsection{Evaluation Protocol}
\label{sec:evaluation_protocol}

For each investigative query $q_i$ in CLUE-ReID, the evaluated agent is required to return a video ID, frame index, and person bounding box, denoted as $\hat{y}_i=(\hat{v}_i,\hat{f}_i,\hat{b}_i)$.
Since the target may appear multiple times across surveillance recordings, we annotate all valid video-frame intervals and corresponding person bounding boxes as ground truth.

To evaluate the investigative capabilities of agents, we adopt three metrics.
First, \textit{Hit Rate (HR)} measures whether the agent discovers a valid spatiotemporal occurrence of the target, reflecting its autonomous exploration capability.
For each query, we define
\begin{equation}
    H_i = \mathbb{I}\left[(\hat{v}_i,\hat{f}_i)\in\mathcal{T}_i\right],
\end{equation}
where $\mathcal{T}_i$ denotes the set of valid video-frame pairs.
Second, \textit{Location Score (LS)} further evaluates fine-grained visual perception by considering the accuracy of the predicted bounding box:
\begin{equation}
    S_i =
    \begin{cases}
    \operatorname{IoU}(\hat{b}_i,b_i^*(\hat{v}_i,\hat{f}_i)),
    & H_i=1,\\
    0, & \text{otherwise},
    \end{cases}
\end{equation}
where $b_i^*$ denotes the ground-truth bounding box at the predicted frame.
HR and LS are computed by averaging $H_i$ and $S_i$ over all queries, respectively.
Finally, \textit{Success Rate (SR@0.5)} measures overall task success, reporting the proportion of queries with $S_i\geq 0.5$, allowing approximate localization while requiring both correct spatiotemporal retrieval and sufficient bounding-box accuracy.

\section{Traceable Visual Harness}
\label{sec:visual_harness}

\begin{figure}[t]
    \centering
    \includegraphics[width=0.99\linewidth]{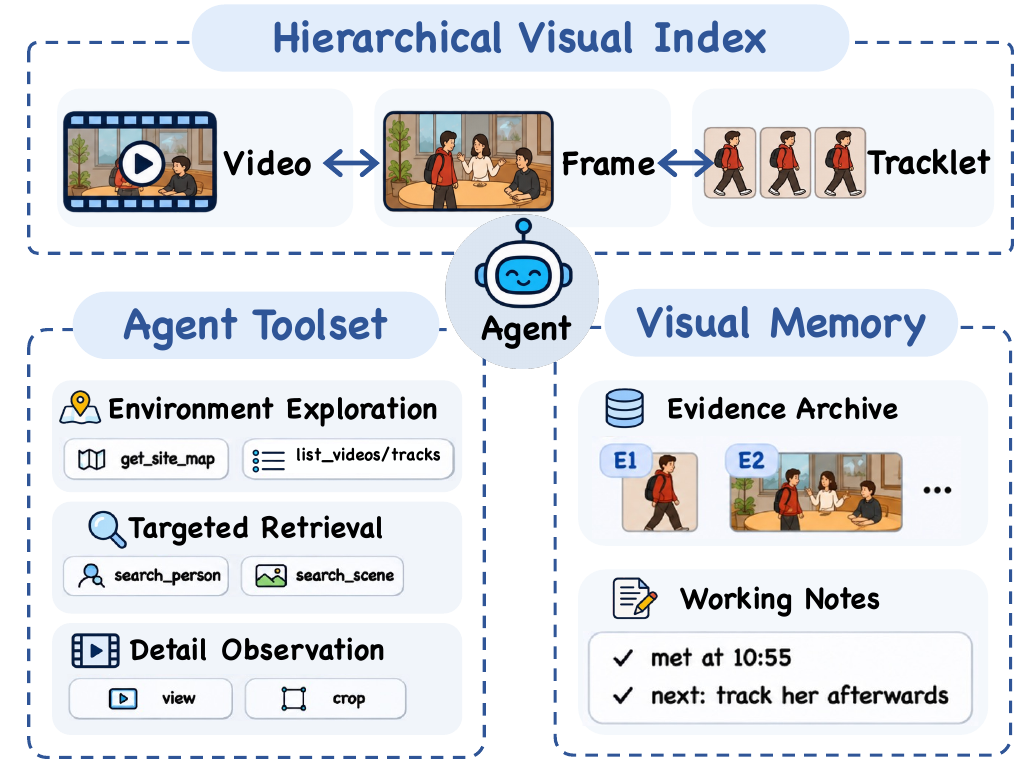}
    \caption{\textbf{Overview of the Traceable Visual Harness (TVH).}
    TVH supports autonomous visual investigation through hierarchical indexing, an agent toolset, and visual memory.}
    \label{fig:tvh_overview}
\end{figure}

Investigative ReID requires agents to explore large-scale surveillance recordings and identify unknown targets through indirect clues.
However, exhaustively inspecting these recordings is impractical, while retrieving isolated person images may overlook the contextual clues needed to understand activities and interactions.
To address these challenges, we develop a \textbf{Traceable Visual Harness (TVH)} that enables agents to autonomously search, inspect, and revisit visual observations.
As illustrated in Fig.~\ref{fig:tvh_overview}, TVH consists of three components: i) \textbf{Hierarchical Visual Index} for efficient and traceable visual retrieval; ii) \textbf{Agent Toolset} for adaptive clue exploration; and iii) \textbf{Visual Memory} for managing scattered clues throughout long-horizon investigations.

\subsection{Hierarchical Visual Index}

To support efficient exploration of extensive surveillance recordings, we construct a hierarchical visual index comprising three levels: \textit{Video}, \textit{Frame}, and \textit{Tracklet}.
At the video level, camera locations and recording timestamps provide spatiotemporal information for navigating the video archive.
At the frame level, we sample and encode full-scene frames to support semantic retrieval of locations, objects, and activities.
At the tracklet level, we employ pretrained detection and tracking models to extract person trajectories, each represented by three representative crops for appearance-based retrieval.
Notably, all indices are constructed directly from the original surveillance recordings without accessing ground-truth identities or event annotations. Beyond efficient retrieval, the hierarchical index preserves connections between different visual levels.
Specifically, each indexed observation retains its source video and frame information, allowing agents to trace retrieved individuals back to their original scenes or discover new candidates through scene inspection.
Such connections enable agents to flexibly alternate between person retrieval and contextual observation as new clues emerge.

\subsection{Agent Toolset}

While hierarchical indexing provides efficient access to surveillance recordings, autonomous investigation further requires agents to determine where to search and what to inspect.
To this end, we design an agent toolset around three complementary capabilities.
Specifically, i) \textit{Environment Exploration} provides camera layouts, viewing directions, recording schedules, and tracklet information through \texttt{get\_site\_map}, \texttt{list\_videos}, and \texttt{list\_tracklets}, helping agents understand the surveillance environment and narrow their exploration scope;
ii) \textit{Targeted Retrieval} enables agents to search for relevant individuals and scenes based on appearance and contextual clues through \texttt{search\_person} and \texttt{search\_scene};
iii) \textit{Detail Observation} supports further inspection of retrieved observations through \texttt{view}, while \texttt{crop} provides fine-grained visual details at the original resolution.
By combining these tools, agents can adaptively explore surveillance recordings, discover new clues, and verify candidate identities without following predefined retrieval procedures.
For final localization, agents must identify the target in an inspected full video frame and submit the corresponding bounding box for evaluation.

\subsection{Visual Memory}

Investigative ReID involves complex, long-horizon investigations that require agents to accumulate scattered clues, track candidate identities, and revise earlier findings as new information emerges.
However, retaining all inspected images in the model context incurs substantial overhead, while relying solely on textual summaries may discard important visual details.
To support effective clue management, TVH maintains two complementary forms of memory: a harness-managed \textbf{Evidence Archive} and agent-maintained \textbf{Working Notes}. Specifically, the Evidence Archive automatically stores inspected images with unique identifiers and source information.
During exploration, recent images remain in the active context, while older images are folded into compact textual references without removing the archived observations.
Agents can revisit these images through \texttt{recall} whenever needed.
Meanwhile, agents can maintain Working Notes through \texttt{update\_notes} to record discovered clues, candidate identities, and investigation progress.
Together, these mechanisms preserve access to historical visual observations while allowing agents to manage their investigations within a limited context.

\section{Experiments}
\label{sec:experiments}

In this section, we conduct extensive experiments on CLUE-ReID to evaluate the investigative capabilities of representative MLLM agents and analyze their investigation behaviors.
Additional experimental details and results are provided in the Supplementary Material.

\subsection{Experimental Setup}
\label{sec:experimental_setup}

\noindent\textbf{Benchmark and Metrics.}
CLUE-ReID comprises 150 queries evenly distributed across three investigative task types, namely, Observation Integration, Association Tracing, and Event Backtracking.
We adopt Hit Rate (HR), Location Score (LS), and Success Rate (SR@0.5) as evaluation metrics.
Additionally, we report the average interaction turns and token consumption to measure execution overhead.

\noindent\textbf{Implementation Details.}
We evaluate seven representative MLLMs, including four API-based models, GPT-6.1 Sol~\cite{openai2026gpt61sol}, Qwen3.8 Flash~\cite{qwen2026qwen38flash}, GLM-5.3-Flash~\cite{zai2026glm53flash}, and DeepSeek-V4.1-Flash-1017~\cite{deepseek2026v41flash1017}, and three open-weight models, Qwen3.8-27B~\cite{qwen2026qwen3827b}, Gemma4-31B~\cite{gemmateam2026gemma4}, and Muse Glimmer-30B~\cite{meta2026museglimmer}.
All models are evaluated using the same TVH environment, with reasoning effort set to high where supported.
Each agent is allowed up to 40 interaction turns, followed by an additional turn for final answer submission if needed.
Further implementation details are provided in the Supplementary Material.

\subsection{Main Results}
\label{sec:main_results}

\begin{table*}[!t]
    \centering
    \caption{Main results on CLUE-ReID with TVH.
    HR, LS, and SR@0.5 denote Hit Rate, Location Score, and Success Rate (IoU $\geq$ 0.5), respectively.
    Turns and Tokens (M) are per-query averages.
    \textbf{Bold} and \underline{underline} indicate the best and second-best performance, respectively.}
    \label{tab:main_results}
    \footnotesize
    \renewcommand{\arraystretch}{1.08}
    \resizebox{0.97\textwidth}{!}{%
    \begin{tabular}{@{}l*{11}{c}@{}}
        \toprule
        \multirow{2}{*}{\textbf{Base Model}}
        & \multicolumn{3}{c}{\textbf{\shortstack{Overall\\(150)}}}
        & \multicolumn{2}{c}{\textbf{\shortstack{Observation\\Integration}}}
        & \multicolumn{2}{c}{\textbf{\shortstack{Association\\Tracing}}}
        & \multicolumn{2}{c}{\textbf{\shortstack{Event\\Backtracking}}}
        & \multicolumn{2}{c}{\textbf{\shortstack{Execution\\Overhead}}} \\
        \cmidrule(lr){2-4}
        \cmidrule(lr){5-6}
        \cmidrule(lr){7-8}
        \cmidrule(lr){9-10}
        \cmidrule(l){11-12}
        & \textbf{HR}
        & \textbf{LS}
        & \textbf{SR@0.5}
        & \textbf{HR}
        & \textbf{LS}
        & \textbf{HR}
        & \textbf{LS}
        & \textbf{HR}
        & \textbf{LS}
        & \textbf{Turns}
        & \textbf{Tokens (M)} \\
        \midrule
        \modellogo{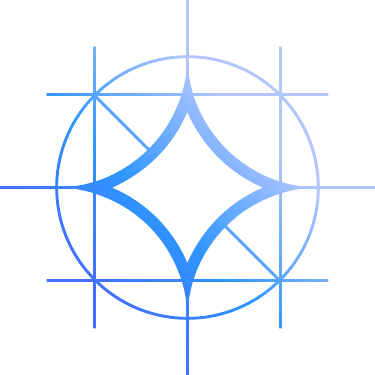} Gemma4-31B~\cite{gemmateam2026gemma4}
        & 0.24 & 0.07 & 0.08 & 0.26 & 0.12 & 0.26 & 0.06 & 0.20 & 0.04 & 14.3 & 0.28 \\
        \modellogo{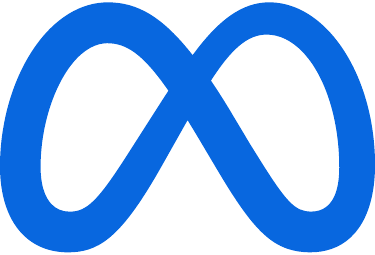} Muse Glimmer-30B~\cite{meta2026museglimmer}
        & 0.22 & 0.06 & 0.05 & 0.20 & 0.06 & 0.24 & 0.06 & 0.22 & 0.07 & 37.9 & 0.99 \\
        \modellogo{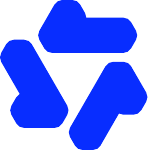} Qwen3.8-27B~\cite{qwen2026qwen3827b}
        & 0.35 & 0.21 & 0.25 & 0.30 & 0.20 & 0.36 & 0.21 & 0.38 & 0.21 & 21.9 & 1.01 \\
        \modellogo{qwen} Qwen3.8 Flash~\cite{qwen2026qwen38flash}
        & \underline{0.50} & \underline{0.34} & \underline{0.41} & \underline{0.42} & \underline{0.32} & \underline{0.48} & \underline{0.33} & \underline{0.60} & \underline{0.37} & 28.2 & 1.40 \\
        \modellogo{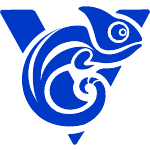} GLM-5.3-Flash~\cite{zai2026glm53flash}
        & 0.44 & 0.31 & \underline{0.41} & 0.40 & 0.29 & 0.40 & 0.27 & 0.52 & 0.36 & 26.4 & 1.50 \\
        \modellogo{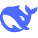} DeepSeek-V4.1-Flash-1017~\cite{deepseek2026v41flash1017}
        & 0.39 & 0.27 & 0.35 & 0.36 & 0.26 & 0.36 & 0.22 & 0.44 & 0.33 & 31.5 & 1.47 \\
        \modellogo{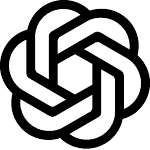} GPT-6.1 Sol~\cite{openai2026gpt61sol}
        & \textbf{0.67} & \textbf{0.58} & \textbf{0.63} & \textbf{0.60} & \textbf{0.52} & \textbf{0.78} & \textbf{0.64} & \textbf{0.64} & \textbf{0.57} & 16.5 & 0.49 \\
        \bottomrule
    \end{tabular}%
    }
\end{table*}

We evaluate seven representative MLLM agents on CLUE-ReID, with the results reported in Table~\ref{tab:main_results}.
From the results, one could have the following observations.
i) Existing MLLM agents still struggle to identify target individuals from indirect clues.
Even the best-performing GPT-6.1 Sol achieves an SR@0.5 of 0.63, while the remaining models achieve at most 0.41, indicating that Investigative ReID remains challenging for current agents.
ii) Models with different capabilities exhibit distinct performance limitations.
For GPT-6.1 Sol, the relatively small gap between HR (0.67) and LS (0.58) suggests that its performance is mainly constrained by target discovery.
In contrast, weaker models such as Gemma4-31B and Muse Glimmer-30B achieve not only low HR but also substantially lower LS, indicating difficulties in both discovering relevant observations and accurately localizing target individuals.
iii) Weaker agents exhibit different failure patterns during autonomous investigation.
For instance, Gemma4-31B tends to terminate investigations prematurely with incorrect answers, averaging only 14.3 turns per query.
In contrast, Muse Glimmer-30B frequently exhausts the 40-turn budget without identifying the target.
These observations suggest that existing agents struggle to balance sufficient clue exploration with timely and reliable decision-making.

\subsection{Direct Retrieval Results}
\label{sec:direct_retrieval}

To investigate whether tasks in CLUE-ReID can be addressed through direct retrieval, we evaluate two person-specific ReID models and four general-purpose embedding models.
Specifically, we construct retrieval galleries from the tracklet- and frame-level indices of TVH, using person crops for ReID models and sampled scene frames for embedding models.
We report Moment R@k based on the annotated answer intervals and Video R@k based on the corresponding video IDs.
From the results in Table~\ref{tab:direct_retrieval}, one could have the following observations.
i) Person-specific ReID models achieve limited retrieval performance, indicating that indirect clues are difficult to match directly with the appearance of unknown targets.
ii) General-purpose embedding models achieve better performance by leveraging contextual information, but still struggle to locate target occurrences.
Even the best-performing model achieves only 0.31 Video R@10 and 0.18 Moment R@10, suggesting that retrieving potentially relevant videos is insufficient to identify the target at the correct time and location.

\begin{table}[!t]
    \centering
    \small
    \caption{Direct retrieval results on CLUE-ReID.
    Moment and Video R@k measure retrieval at the temporal and video levels, respectively.
    \textbf{Bold} and \underline{underline} indicate the best and second-best results.}
    \label{tab:direct_retrieval}
    \begin{tabular}{@{}lcccc@{}}
        \toprule
        \multirow{2}{*}{Retrieval Model}
        & \multicolumn{2}{c}{Moment}
        & \multicolumn{2}{c}{Video} \\
        \cmidrule(lr){2-3}\cmidrule(lr){4-5}
        & R@5 & R@10 & R@5 & R@10 \\
        \midrule
        \rowcolor{gray!12}
        \multicolumn{5}{@{}l}{\textbf{\textit{Person-specific Retrieval Models}}} \\
        FAFA~\cite{liu2025fafa}
        & 0.05 & 0.08 & 0.09 & 0.15 \\
        Instruct-ReID~\cite{he2024instructreid}
        & 0.00 & 0.02 & 0.01 & 0.04 \\
        \midrule
        \rowcolor{gray!12}
        \multicolumn{5}{@{}l}{\textbf{\textit{General-purpose Embedding Models}}} \\
        Qwen3-VL-Emb.-2B~\cite{li2026qwen3vlembedding}
        & \textbf{0.13} & 0.13 & \underline{0.19} & 0.21 \\
        Qwen3-VL-Emb.-8B~\cite{li2026qwen3vlembedding}
        & \underline{0.11} & \textbf{0.18} & \textbf{0.21} & \textbf{0.31} \\
        WeMM-Embedding-4B~\cite{zhou2026wemmembedding}
        & 0.09 & 0.13 & 0.15 & 0.23 \\
        WeMM-Embedding-9B~\cite{zhou2026wemmembedding}
        & 0.09 & \underline{0.16} & \underline{0.19} & \underline{0.25} \\
        \bottomrule
    \end{tabular}
\end{table}

\subsection{Ablation and Analytic Studies}
\label{sec:ablation_studies}

In this section, we conduct ablation and analytic studies to investigate the effectiveness of TVH and further understand the investigation behaviors of MLLM agents.

\begin{figure*}[!t]
    \centering
    \begin{minipage}[t]{0.33\textwidth}
        \vspace{0pt}
        \centering
        \captionof{table}{Ablation results of TVH.}
        \label{tab:ablation}
        \footnotesize
        \renewcommand{\arraystretch}{1.12}
        \resizebox{\linewidth}{!}{%
        \begin{tabular}{@{}lcccc@{}}
            \toprule
            \textbf{Setting}
            & \textbf{HR}
            & \textbf{LS}
            & \textbf{Turns}
            & \textbf{Tok. (M)} \\
            \midrule
            Full TVH
            & \textbf{0.39} & \textbf{0.27} & 31.5 & 1.47 \\
            \midrule
            \textit{w/o} Hierarchical Visual Index
            & 0.19 & 0.14 & 35.5 & 1.61 \\
            \multicolumn{5}{@{}l}{\textit{Agent Toolset}} \\
            \quad \textit{w/o} Environment Exploration
            & 0.35 & 0.26 & 29.8 & 1.21 \\
            \quad \textit{w/o} Targeted Retrieval
            & 0.29 & 0.19 & 34.1 & 1.53 \\
            \quad \textit{w/o} Detail Observation
            & 0.30 & 0.13 & 27.1 & 1.68 \\
            \textit{w/o} Visual Memory
            & 0.37 & 0.25 & 32.6 & 1.41 \\
            \bottomrule
        \end{tabular}%
        }
    \end{minipage}
    \hfill
    \begin{minipage}[t]{0.65\textwidth}
        \vspace{0pt}
        \centering
        \includegraphics[width=\linewidth]{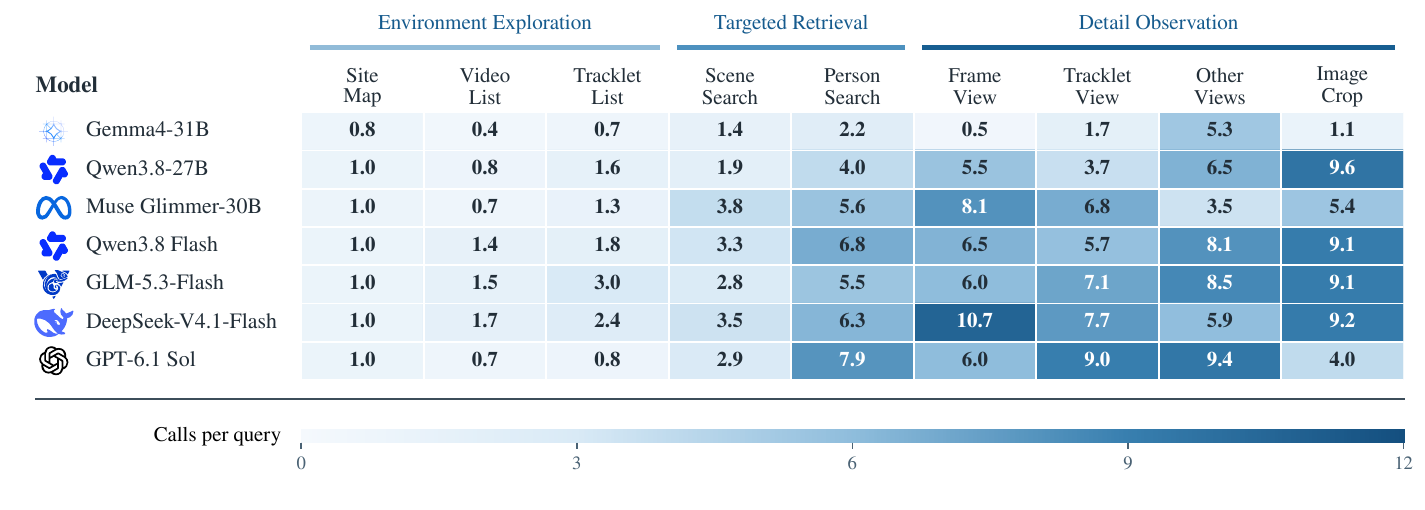}
        \captionof{figure}{Average tool calls per query across agents.}
        \label{fig:tool_usage}
    \end{minipage}
\end{figure*}

\noindent\textbf{Ablation Studies.}
To verify the importance of different TVH designs, we conduct ablation experiments using DeepSeek-V4.1-Flash-1017, with the results reported in Table~\ref{tab:ablation}.
From the results, one could have the following observations.
i) Hierarchical visual indexing plays an important role in autonomous investigation.
Removing the hierarchical index reduces HR from 0.39 to 0.19 and LS from 0.27 to 0.14, while increasing both interaction turns and token consumption.
Such a phenomenon indicates that organizing surveillance recordings across multiple visual levels facilitates effective clue exploration while reducing investigation overhead.
ii) The three categories of tools support autonomous investigation from complementary perspectives.
Removing environment exploration slightly reduces HR from 0.39 to 0.35, suggesting that camera layouts and recording schedules provide useful guidance for navigating surveillance recordings.
Without targeted retrieval, HR decreases from 0.39 to 0.29, highlighting the importance of efficiently discovering relevant individuals and scenes from extensive recordings.
In contrast, removing detail observation leads to a more pronounced decrease in LS from 0.27 to 0.13, indicating that fine-grained visual inspection is particularly important for verifying candidate identities and accurately localizing targets.
iii) Visual memory further improves both HR and LS, suggesting its potential benefit in managing scattered clues throughout long-horizon investigations.

\begin{figure*}[!t]
    \centering
    \includegraphics[width=\linewidth]{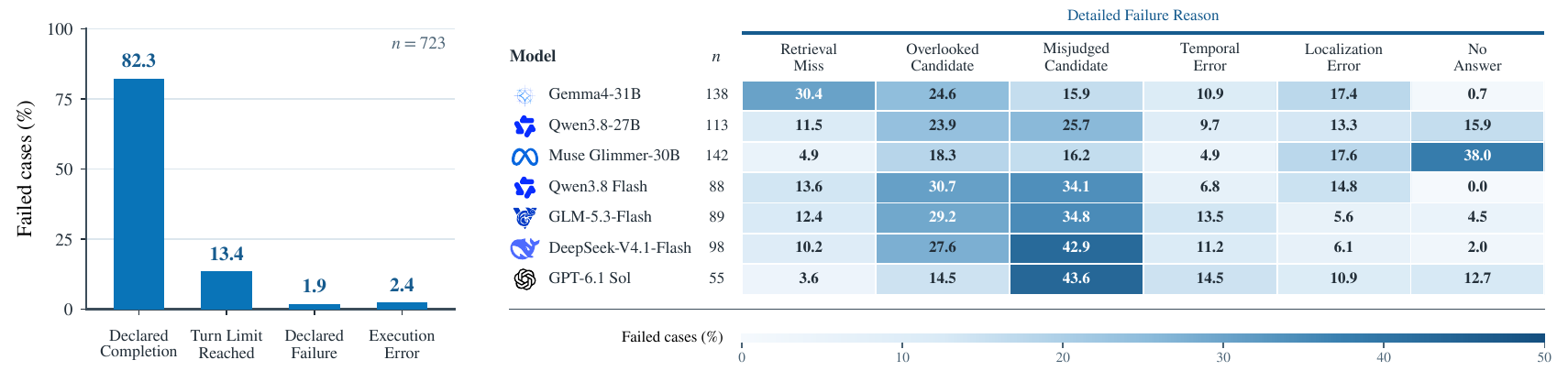}
    \caption{\textbf{Failure analysis on CLUE-ReID.}
    \textbf{Left:} Termination statuses of failed investigations.
    \textit{Declared Completion} denotes incorrect answer submission;
    \textit{Turn Limit Reached} indicates exhaustion of the 40-turn budget, with or without a final answer;
    \textit{Declared Failure} denotes voluntary abandonment;
    and \textit{Execution Error} refers to runtime failures.
    \textbf{Right:} Distribution of failure reasons.
    \textit{Retrieval Miss} indicates that the correct video never appeared in the investigation;
    \textit{Overlooked Candidate} means it was retrieved but not inspected;
    \textit{Misjudged Candidate} means it was inspected but another video was selected;
    \textit{Temporal Error} denotes an incorrect frame within the correct video;
    \textit{Localization Error} denotes an incorrect or imprecise bounding box at the correct moment;
    and \textit{No Answer} indicates that no final prediction was submitted.}
    \label{fig:failure_analysis}
\end{figure*}

\noindent\textbf{Tool Usage Analysis.}
To investigate how different agents conduct autonomous investigations, we analyze their tool usage patterns in Fig.~\ref{fig:tool_usage}.
From the results, one could have the following observations.
i) \textbf{Environment exploration exhibits relatively consistent usage patterns across models.}
Most agents invoke \texttt{get\_site\_map} and \texttt{list\_videos} early in the investigation to understand camera layouts and available recordings, with relatively few subsequent calls.
ii) \textbf{Targeted retrieval reveals notable differences between stronger and weaker models.}
Most models invoke \texttt{search\_person} more frequently than \texttt{search\_scene}.
This may be because scene retrieval is mainly used to narrow the search scope, while person retrieval is more frequently needed to explore candidate individuals.
Notably, GPT-6.1 Sol performs 7.9 calls to \texttt{search\_person} per query, compared with only 2.2 for Gemma4-31B, which may partly explain their substantial performance gap in target discovery.
iii) \textbf{Detail observation is frequently employed across models, but the usage patterns differ.}
Interestingly, GPT-6.1 Sol invokes \texttt{view} more frequently for tracklet inspection while requiring substantially fewer calls to \texttt{crop} than most other models.
This phenomenon could be attributed to its stronger visual understanding, allowing it to identify and verify target individuals through direct inspection without relying heavily on enlarged visual details.

\noindent\textbf{Failure Analysis.}
To investigate the limitations of existing agents, we analyze failed investigations on CLUE-ReID in terms of failure reasons.
From Fig.~\ref{fig:failure_analysis}, one could have the following observations.
i) \textbf{Most agents fail to recognize incorrect conclusions.}
Over 82\% of failures involve incorrect answer submissions, indicating limited reliability in self-verification.
ii) \textbf{Retrieval failures vary considerably across models.}
Retrieval misses account for 30.4\% of Gemma4-31B failures but only 3.6\% of GPT-6.1 Sol failures, possibly due to differences in visual query construction.
iii) \textbf{Fine-grained visual discrimination remains challenging.}
Even for GPT-6.1 Sol, 43.6\% of failures involve inspecting the correct video but ultimately selecting another, highlighting difficulties in candidate verification.
iv) \textbf{Models exhibit distinct termination behaviors.}
Trajectory analyses in the Supplementary Material reveal that GPT-6.1 Sol often actively invokes \texttt{give\_up} when uncertain (12.7\% no answer), whereas Muse Glimmer-30B frequently exhausts its interaction budget (38.0\% no answer).
Other models tend to submit incorrect answers rather than abstain, reflecting different capabilities in uncertainty assessment and decision-making.

\section{Conclusion}
In this work, we introduce Investigative ReID, a new person re-identification paradigm that requires agents to autonomously discover unknown individuals through indirect clues rather than directly matching specified targets.
To facilitate the evaluation, we construct CLUE-ReID, a benchmark covering three investigative task types through identity-anchored annotation and graph-grounded task construction.
Furthermore, we develop a Traceable Visual Harness (TVH) to support autonomous clue exploration, detailed visual inspection, and long-horizon investigation.
Extensive experiments on CLUE-ReID reveal substantial limitations of existing MLLM agents in investigative person search.
Notably, even the strongest agent frequently fails to identify the correct targets despite inspecting relevant videos, highlighting persistent challenges in fine-grained visual discrimination.
We hope CLUE-ReID will facilitate future research toward more capable and reliable agentic person search.

\section*{LLM Usage Statement}

LLM-based tools were used to assist the authors with language refinement and code development under human supervision.
During benchmark construction, MLLMs were employed to generate investigative query drafts and identify potential ambiguities, followed by human verification and refinement.
Representative MLLM agents were also evaluated on the proposed benchmark, as detailed in the experimental setup.
All research designs, annotations, experimental results, and conclusions were reviewed and validated by the authors.

{
    \small
    \bibliographystyle{ieeenat_fullname}
    \bibliography{main}
}

\clearpage
\maketitlesupplementary
\appendix
\addtocontents{toc}{\protect\setcounter{tocdepth}{2}}
\setcounter{tocdepth}{2}
\tableofcontents
\section{Benchmark Construction Details}
\label{sec:benchmark_construction_details}

In this section, we provide further details on the construction of CLUE-ReID.
Specifically, we first introduce the surveillance data curation process in Section~\ref{sec:supp_surveillance_data_curation}.
After that, we elaborate on the construction strategies for the three investigative tasks and present the corresponding statistical analyses in Section~\ref{sec:supp_benchmark_construction_statistics}.

\subsection{Surveillance Data Curation}
\label{sec:supp_surveillance_data_curation}

\subsubsection{Data Source}
We construct CLUE-ReID from the Multiview Extended Video with Activities (MEVA) dataset~\cite{corona2021meva}, which was originally developed for activity detection in surveillance scenarios.
Rather than collecting isolated activities, MEVA organizes participants into groups performing complex scenarios across overlapping and non-overlapping camera views, together with spontaneous background activities.
Notably, these scenarios involve recurring individuals and interpersonal interactions across different locations and recording days, introducing variations in clothing, viewpoints, and environmental conditions.
Moreover, MEVA provides daily enrollment photographs associated with unique participant identities, which serve as valuable references for establishing identity consistency across surveillance recordings.

\subsubsection{Video Selection and Curation}
We select surveillance recordings from MEVA collected in March 2018, initially covering eight dates (March 5, 7, 9, and 11--15).
Since only one video is available for March 14, we exclude this date and retain the remaining seven days.
These recordings cover 28 cameras, including 24 RGB cameras and four infrared cameras.
However, not all camera views are suitable for constructing reliable investigative tasks, due to variations in viewpoint stability, redundant coverage, and person visibility.
We therefore select cameras based on the following three criteria.

\begin{table}[t]
    \centering
    \caption{\textbf{Camera and video statistics of CLUE-ReID.}
    The curated gallery contains 1,552 videos from 11 cameras across four locations.}
    \label{tab:camera_statistics}
    \begin{tabular}{@{}llr@{}}
        \toprule
        \textbf{Camera} & \textbf{Location} & \textbf{Videos} \\
        \midrule
        G299 & School / Gymnasium & 153 \\
        G420 & School / Lobby & 155 \\
        G421 & School / Cafe & 144 \\
        G423 & School / Hallway & 156 \\
        G638 & School / Plaza & 90 \\
        \midrule
        G329 & Admin / Hallway & 136 \\
        \midrule
        G331 & Bus Station / Waiting Room & 144 \\
        G506 & Bus Station / Entrance & 143 \\
        G340 & Bus Station / Outdoor & 145 \\
        \midrule
        G508 & Subway / Concourse & 142 \\
        G509 & Subway / Entrance & 144 \\
        \midrule
        \textbf{11 Cameras} & \textbf{4 Locations} & \textbf{1,552 Videos} \\
        \bottomrule
    \end{tabular}
\end{table}
\begin{figure*}[!t]
    \centering
    \includegraphics[width=0.98\linewidth]{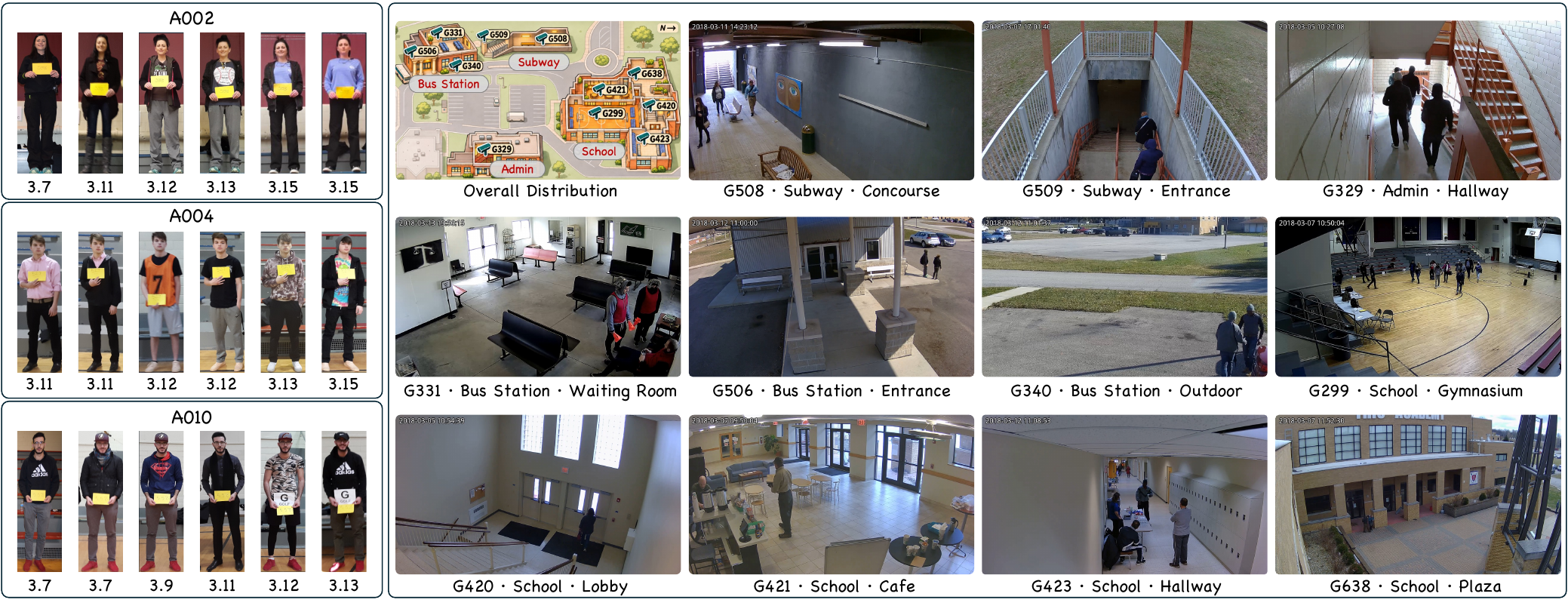}
    \caption{\textbf{Representative identities and surveillance scenes in CLUE-ReID.}
    The left panel shows daily enrollment photographs of three participants, illustrating clothing variations across recording days.
    The right panel presents the camera distribution and representative views of the 11 selected cameras, highlighting the diversity of surveillance environments.}
    \label{fig:surveillance_examples}
\end{figure*}

\begin{enumerate}
    \item \textbf{Recording Consistency.}
    We exclude the four infrared cameras to maintain a consistent RGB modality.
    Moreover, we discard cameras operating in patrol mode with substantial viewpoint changes (G300 and G339), as well as the vertically oriented camera G639, to ensure stable viewpoints and simplify subsequent processing.

    \item \textbf{Camera Coverage.}
    Highly overlapping camera views may capture the same events repeatedly, introducing redundant observations and complicating the construction of investigative queries.
    To mitigate this issue, we retain cameras with clearer views or more comprehensive scene coverage.
    For example, G329 captures both the staircase and its exit in the administrative building, whereas G326 mainly covers the exit.
    We therefore retain G329 over G326.
    Similarly, we retain G299, G506, and G420 over G330, G505, and G419, respectively.

    \item \textbf{Person Visibility.}
    To ensure that individuals and their activities are clearly observable, we exclude six distant-view cameras (G424, G436, G341, G336, G328, and G301), where individuals are often too small for reliable visual inspection.
\end{enumerate}

After the above selection, we obtain a curated surveillance gallery comprising 1,552 videos from 11 cameras across four locations and seven recording days.
Each video lasts approximately five minutes, with the original timestamps and camera metadata preserved for subsequent spatiotemporal reasoning.
Detailed camera locations and video statistics are summarized in Table~\ref{tab:camera_statistics}.
As illustrated in Fig.~\ref{fig:surveillance_examples}, the selected cameras cover diverse indoor and outdoor environments, providing rich contexts for different human activities and interpersonal interactions.
Moreover, the representative participants exhibit noticeable clothing changes across recording days, posing additional challenges to cross-day identity association.
Together, these characteristics provide a foundation for constructing investigative tasks that require associating scattered clues across different times, locations, and appearances.

\subsection{Benchmark Construction and Statistics}
\label{sec:supp_benchmark_construction_statistics}

\subsubsection{Task Formulation}
As formulated in the main paper, Investigative ReID aims to identify and spatiotemporally localize targets through indirect clues, rather than directly matching explicitly specified target appearances.
To characterize different forms of indirect clues, CLUE-ReID defines three investigative tasks according to their underlying clue relationships.
Specifically, i) \textit{Observation Integration} associates scattered observations of the same individual to locate a particular target occurrence;
ii) \textit{Association Tracing} identifies targets through spatiotemporal and interaction-based associations with reference individuals;
and iii) \textit{Event Backtracking} traces observed event outcomes to identify the individuals responsible for preceding activities.

\begin{figure*}[!t]
    \centering
    \includegraphics[width=0.9\linewidth]{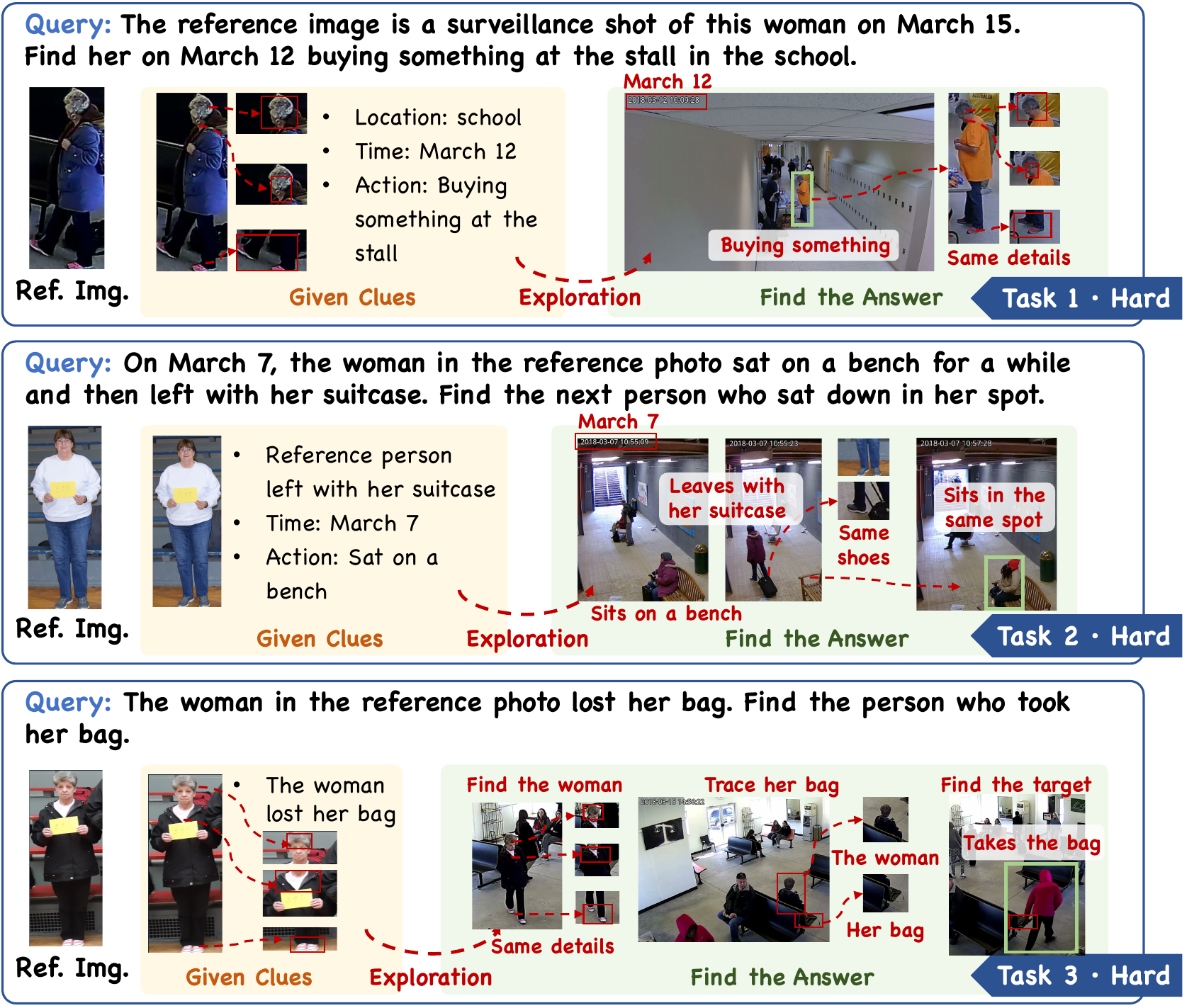}
    \caption{\textbf{Representative cases of the three investigative tasks in CLUE-ReID.}
    From top to bottom, the first task requires associating different appearances of the same individual through fine-grained visual clues;
    the second task requires identifying a target by tracing the sequence of activities involving different individuals at a shared location;
    and the third task requires autonomously discovering relevant events to identify the person responsible for a missing bag, without a known incident time or location.
    These cases illustrate the distinct investigative challenges posed by indirect clues beyond direct visual matching.}
    \label{fig:task_examples}
\end{figure*}

Representative cases of the three tasks are illustrated in Fig.~\ref{fig:task_examples}.
For \textit{Observation Integration}, given a reference image from March 15, the agent must locate a woman purchasing something at a school stall on March 12.
Since multiple individuals made purchases at the stall that day and the woman wore substantially different clothing, identifying her requires combining activity clues with fine-grained visual details to establish her identity across observations.
For \textit{Association Tracing}, the agent must identify the next person who sits in the same spot after the reference woman leaves a bench with her suitcase.
This requires first recognizing the reference woman despite her appearance changes, and then tracing the sequence of activities at the bench to distinguish the target from other nearby individuals.
For \textit{Event Backtracking}, the agent is given a reference image of a woman who lost her bag and must identify the person who took it.
Unlike the previous cases, neither the incident time nor its location is specified, and the intermediate events remain unknown, requiring the agent to autonomously discover relevant observations and trace the missing bag to the responsible individual.
Together, these cases demonstrate that identifying targets from indirect clues requires uncovering and connecting observations beyond those explicitly provided in the initial query.

\subsubsection{Task Construction}
To construct the three investigative tasks described above, we develop task-specific sampling strategies based on the spatiotemporal graph introduced in the main paper.
Specifically, we sample subgraphs capturing different clue relationships and provide their associated surveillance clips to GPT-6.1 Sol for query generation, followed by human refinement.
The sampling strategies are detailed as follows.

\begin{enumerate}
    \item \textbf{Observation Integration.}
    We sample multiple observations of the same individual across different recording days or appearance states, together with their associated activities and spatiotemporal information.
    Among these observations, one is designated as the target, while the others serve as reference clues.
    The resulting queries combine reference appearances with activity and spatiotemporal constraints to specify a target occurrence without directly revealing its appearance.

    \item \textbf{Association Tracing.}
    We sample connected subgraphs involving multiple individuals linked through interpersonal interactions or spatiotemporal relationships.
    These associations may arise from direct interactions, such as talking or walking together, or from temporally related activities at a shared location.
    We then designate one individual as the target and use the remaining individuals and their associated events as clues to construct queries requiring cross-person association tracing.

    \item \textbf{Event Backtracking.}
    Unlike the above two tasks, we first identify event categories that may produce observable consequences, such as object placement, abandonment, or removal.
    For each selected event, we further identify a subsequent observation capturing its outcome.
    Notably, we require the event and its outcome to appear in different video clips to prevent the task from being reduced to single-video understanding.
    Based on these event-outcome relationships, we construct queries that require tracing the observed consequences back to the preceding events and their responsible individuals.
\end{enumerate}

After query generation, we further employ an MLLM to search the spatiotemporal graph for alternative cases satisfying the same clues, thereby identifying potential ambiguities.
Three human annotators then inspect the corresponding surveillance recordings in parallel and cross-check their annotations to verify identity associations, resolve ambiguities, and refine query descriptions.
Queries with ambiguous target identities are excluded, while all valid video-frame intervals and corresponding target bounding boxes are manually confirmed to ensure reliable ground-truth annotations.

\subsubsection{Benchmark Statistics}

\begin{figure}[t]
    \centering
    \includegraphics[width=\linewidth]{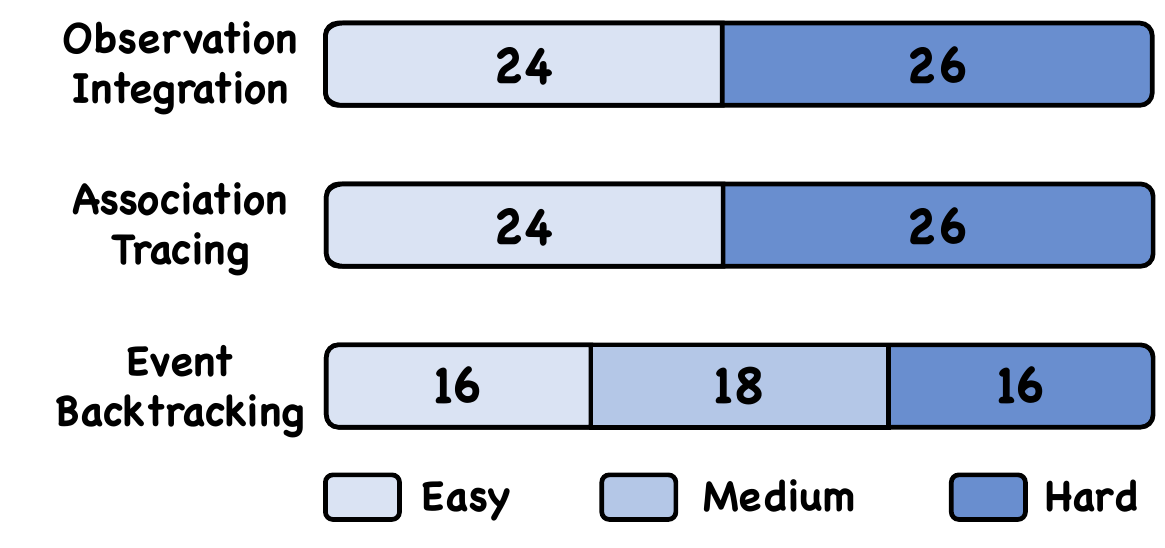}
        \caption{\textbf{Difficulty distribution of CLUE-ReID.} Each bar represents 50 investigative queries from one task, with different colors indicating difficulty levels and numbers denoting the corresponding query counts.}
    \label{fig:difficulty_distribution}
\end{figure}

To characterize different levels of investigative difficulty, we establish task-specific difficulty criteria.
For \textit{Observation Integration}, we distinguish easy and hard cases based on the appearance discrepancy between reference and target observations of the same individual.
Easy cases retain recognizable visual characteristics despite certain appearance changes, whereas hard cases involve substantial clothing differences, requiring fine-grained details, such as the matching footwear and earrings shown in the first case of Fig.~\ref{fig:task_examples}, for reliable identity association.
For \textit{Association Tracing}, difficulty depends on the degree of appearance change that must be resolved to identify the clue individual in relevant surveillance observations.
Easy cases retain recognizable appearance characteristics, whereas hard cases involve substantial changes that complicate the identification of the clue individual and subsequent association tracing, as illustrated by the second case in Fig.~\ref{fig:task_examples}.
For \textit{Event Backtracking}, we define three difficulty levels according to the contextual information available in the initial visual clues.
Easy cases provide relatively clear temporal or scene information, medium cases obscure part of the event or scene context, and hard cases retain only isolated person or object crops with little indication of the incident time or location, as illustrated by the third case in Fig.~\ref{fig:task_examples}.

Following these criteria, CLUE-ReID comprises 150 investigative queries, evenly distributed across the three tasks.
As shown in Fig.~\ref{fig:difficulty_distribution}, Observation Integration and Association Tracing each contain 24 easy and 26 hard queries, while Event Backtracking contains 16 easy, 18 medium, and 16 hard queries.

\section{Additional Experiments}
\label{sec:additional_experiments}

In this section, we conduct additional experiments to provide a more comprehensive evaluation and analysis of CLUE-ReID and the Traceable Visual Harness (TVH).

\subsection{Detailed Experimental Setup}
\label{sec:supp_experimental_setup}

In this section, we provide further implementation details of TVH to facilitate the reproduction of our experiments.
Specifically, the four API-based models are accessed through their respective APIs, while the three open-weight models are deployed using vLLM on four NVIDIA A800 80GB GPUs.
For hierarchical visual indexing, we employ YOLO26x~\cite{jocher2026yolo26} and ByteTrack~\cite{zhang2022bytetrack} for person detection and tracking, obtaining 50,053 valid tracklets.
Each tracklet is represented by three selected person crops, resulting in 150,159 images for person-level retrieval.
Meanwhile, surveillance recordings are sampled at two-second intervals, yielding 228,923 frames for scene-level retrieval.
Both galleries are encoded using Qwen3-VL-Embedding-8B, which also serves as the query encoder.
During investigation, both retrieval tools return the top 10 candidates by default.
To manage visual context, TVH retains up to eight recent images, while earlier observations remain accessible through recall.

\begin{table*}[!t]
    \centering
    \caption{\textbf{Difficulty-wise performance on CLUE-ReID with TVH.}
    We report SR@0.5 across different difficulty levels.
    \textbf{Bold} and \underline{underline} indicate the best and second-best results, respectively.}
    \label{tab:difficulty_results}
    \footnotesize
    \renewcommand{\arraystretch}{1.08}
    \resizebox{0.97\textwidth}{!}{%
    \begin{tabular}{@{}l*{7}{c}@{}}
        \toprule
        \multirow{2}{*}{\textbf{Base Model}}
        & \multicolumn{2}{c}{\textbf{Observation Integration}}
        & \multicolumn{2}{c}{\textbf{Association Tracing}}
        & \multicolumn{3}{c}{\textbf{Event Backtracking}} \\
        \cmidrule(lr){2-3}
        \cmidrule(lr){4-5}
        \cmidrule(l){6-8}
        & Easy & Hard
        & Easy & Hard
        & Easy & Medium & Hard \\
        \midrule
        \modellogo{gemma} Gemma4-31B~\cite{gemmateam2026gemma4}
        & 0.29 & 0.00 & 0.04 & 0.08 & 0.00 & 0.11 & 0.00 \\

        \modellogo{meta} Muse Glimmer-30B~\cite{meta2026museglimmer}
        & 0.04 & 0.04 & 0.08 & 0.00 & 0.06 & 0.11 & 0.06 \\

        \modellogo{qwen} Qwen3.8-27B~\cite{qwen2026qwen3827b}
        & 0.42 & 0.08 & 0.38 & 0.15 & 0.31 & 0.28 & 0.12 \\

        \modellogo{qwen} Qwen3.8 Flash~\cite{qwen2026qwen38flash}
        & \underline{0.62} & \underline{0.15}
        & 0.54 & \underline{0.27}
        & \underline{0.69} & 0.44 & \underline{0.25} \\

        \modellogo{glmv} GLM-5.3-Flash~\cite{zai2026glm53flash}
        & \underline{0.62} & \underline{0.15}
        & \underline{0.58} & 0.12
        & 0.62 & \underline{0.56} & \textbf{0.31} \\

        \modellogo{deepseek} DeepSeek-V4.1-Flash-1017~\cite{deepseek2026v41flash1017}
        & 0.54 & \underline{0.15}
        & 0.46 & 0.08
        & 0.56 & \underline{0.56} & 0.19 \\

        \modellogo{openai} GPT-6.1 Sol~\cite{openai2026gpt61sol}
        & \textbf{0.79} & \textbf{0.35}
        & \textbf{0.88} & \textbf{0.54}
        & \textbf{0.88} & \textbf{0.72} & \textbf{0.31} \\
        \midrule
        Average
        & 0.48 & 0.13 & 0.42 & 0.18 & 0.45 & 0.40 & 0.18 \\
        \bottomrule
    \end{tabular}%
    }
\end{table*}

\subsection{Difficulty-wise Performance Analysis}
\label{sec:supp_difficulty_analysis}

To investigate the influence of task difficulty on investigative performance, we evaluate seven MLLM agents across different difficulty levels, with the results reported in Table~\ref{tab:difficulty_results}.
From the results, one could have the following observations.
i) \textbf{Increasing task difficulty leads to consistent performance degradation across capable agents.}
Except for the two weakest models, Gemma4-31B and Muse Glimmer-30B, the evaluated agents generally exhibit declining performance as difficulty increases, supporting the validity of the difficulty settings in CLUE-ReID.
ii) \textbf{Fine-grained person recognition remains challenging under substantial appearance changes.}
For Observation Integration and Association Tracing, the average SR@0.5 drops from 0.48 to 0.13 and from 0.42 to 0.18, respectively.
While frontier agents can associate individuals with consistent appearances, substantial clothing changes expose their limitations in fine-grained person recognition.
iii) \textbf{Autonomous investigation becomes considerably harder without spatiotemporal clues.}
For Event Backtracking, the average SR@0.5 decreases slightly from 0.45 to 0.40 between easy and medium cases, suggesting that capable agents could compensate for partially missing contextual information through autonomous exploration.
However, the performance drops sharply to 0.18 when only isolated person or object crops are provided, revealing the difficulty of autonomously discovering intermediate clues and tracing responsible individuals without spatiotemporal guidance.

\begin{table}[!t]
    \centering
    \caption{\textbf{Effect of query rewriting on direct retrieval.}
    We report Moment R@10 using original and rewritten queries under text-only and text-image retrieval settings.
    Instruct-ReID requires a query image, so its text-only setting is not applicable.
    Bold indicates the best results.}
    \label{tab:query_rewriting}
    \footnotesize
    \renewcommand{\arraystretch}{1.08}
    \resizebox{\columnwidth}{!}{%
    \begin{tabular}{@{}l*{4}{c}@{}}
        \toprule
        \multirow{2}{*}{\textbf{Retrieval Model}}
        & \multicolumn{2}{c}{\textbf{Text Only}}
        & \multicolumn{2}{c}{\textbf{Text + Image}} \\
        \cmidrule(lr){2-3}
        \cmidrule(l){4-5}
        & Original & Rewritten
        & Original & Rewritten \\
        \midrule
        \rowcolor{gray!12}
        \multicolumn{5}{@{}l}{\textbf{\textit{Person-specific Retrieval Models}}} \\
        FAFA~\cite{liu2025fafa}
        & 0.05 & 0.07 & 0.08 & 0.13 \\
        Instruct-ReID~\cite{he2024instructreid}
        & -- & -- & 0.02 & 0.01 \\
        \midrule
        \rowcolor{gray!12}
        \multicolumn{5}{@{}l}{\textbf{\textit{General-purpose Embedding Models}}} \\
        Qwen3-VL-Emb.-2B~\cite{li2026qwen3vlembedding}
        & 0.07 & \textbf{0.17} & 0.13 & \textbf{0.15} \\
        Qwen3-VL-Emb.-8B~\cite{li2026qwen3vlembedding}
        & 0.10 & 0.13 & \textbf{0.18} & \textbf{0.15} \\
        WeMM-Emb.-4B~\cite{zhou2026wemmembedding}
        & 0.10 & 0.12 & 0.13 & 0.11 \\
        WeMM-Emb.-9B~\cite{zhou2026wemmembedding}
        & \textbf{0.11} & 0.15 & 0.16 & \textbf{0.15} \\
        \bottomrule
    \end{tabular}%
    }
\end{table}

\begin{table}[!t]
    \centering
    \caption{\textbf{Comparison with representative agent baselines on CLUE-ReID.}
    Turns and Tokens (M) are per-query averages.
    \textbf{Bold} indicates the best results for each base model.}
    \label{tab:agent_baselines}
    \footnotesize
    \renewcommand{\arraystretch}{1.10}
    \setlength{\tabcolsep}{4pt}
    \resizebox{\linewidth}{!}{%
    \begin{tabular}{@{}llcccc@{}}
        \toprule
        \textbf{Base Model} & \textbf{Approach}
        & \textbf{HR} & \textbf{LS}
        & \textbf{Turns} & \textbf{Tokens (M)} \\
        \midrule
        \multirow{3}{*}{\modellogo{openai} GPT-6.1 Sol~\cite{openai2026gpt61sol}}
        & Codex
        & 0.51 & 0.46 & 32.2 & 1.49 \\
        & Codex + Captions
        & \textbf{0.67} & \textbf{0.60} & 23.5 & 1.49 \\
        & \cellcolor{gray!10}TVH (Ours)
        & \cellcolor{gray!10}\textbf{0.67}
        & \cellcolor{gray!10}0.58
        & \cellcolor{gray!10}\textbf{16.5}
        & \cellcolor{gray!10}\textbf{0.49} \\
        \midrule
        \multirow{3}{*}{\modellogo{qwen} Qwen3.8-27B~\cite{qwen2026qwen3827b}}
        & Codex
        & 0.10 & 0.06 & 39.7 & 1.71 \\
        & Codex + Captions
        & 0.27 & 0.20 & 37.3 & 1.89 \\
        & \cellcolor{gray!10}TVH (Ours)
        & \cellcolor{gray!10}\textbf{0.35}
        & \cellcolor{gray!10}\textbf{0.21}
        & \cellcolor{gray!10}\textbf{21.9}
        & \cellcolor{gray!10}\textbf{1.01} \\
        \bottomrule
    \end{tabular}%
    }
\end{table}

\begin{table*}[!t]
    \centering
    \caption{Ablation results of TVH across three MLLM agents.
    HR and LS denote Hit Rate and Location Score, respectively.
    Turns denotes the number of interaction rounds,
    and Tok. (M) denotes token consumption in millions.
    Bold indicates the best HR and LS for each model.}
    \label{tab:supp_ablation}
    \footnotesize
    \setlength{\tabcolsep}{3pt}
    \renewcommand{\arraystretch}{1.15}
    \resizebox{\textwidth}{!}{%
    \begin{tabular}{@{}l*{12}{c}@{}}
        \toprule
        \multirow{2}{*}{\textbf{Setting}}
        & \multicolumn{4}{c}{\textbf{DeepSeek-V4.1-Flash-1017}}
        & \multicolumn{4}{c}{\textbf{GPT-6.1 Sol}}
        & \multicolumn{4}{c}{\textbf{Qwen3.8-27B}} \\
        \cmidrule(lr){2-5}
        \cmidrule(lr){6-9}
        \cmidrule(l){10-13}
        & \textbf{HR} & \textbf{LS} & \textbf{Turns} & \textbf{Tok. (M)}
        & \textbf{HR} & \textbf{LS} & \textbf{Turns} & \textbf{Tok. (M)}
        & \textbf{HR} & \textbf{LS} & \textbf{Turns} & \textbf{Tok. (M)} \\
        \midrule
        \rowcolor{gray!10}
        Full TVH
        & \textbf{0.39} & \textbf{0.27} & 31.5 & 1.47
        & \textbf{0.67} & \textbf{0.58} & 16.5 & 0.49
        & \textbf{0.35} & 0.21 & 21.9 & 1.01 \\

        \textit{w/o} Hierarchical Visual Index
        & 0.19 & 0.14 & 35.5 & 1.61
        & 0.49 & 0.43 & 23.7 & 0.81
        & 0.18 & 0.11 & 29.1 & 1.46 \\

        \addlinespace[2pt]
        \multicolumn{13}{@{}l}{\textit{Agent Toolset}} \\

        \hspace{1em}\textit{w/o} Environment Exploration
        & 0.35 & 0.26 & 29.8 & 1.21
        & 0.60 & 0.51 & 17.8 & 0.60
        & 0.33 & 0.21 & 23.0 & 1.06 \\

        \hspace{1em}\textit{w/o} Targeted Retrieval
        & 0.29 & 0.19 & 34.1 & 1.53
        & 0.60 & 0.53 & 20.9 & 0.73
        & 0.31 & 0.20 & 27.3 & 1.42 \\

        \hspace{1em}\textit{w/o} Detail Observation
        & 0.30 & 0.13 & 27.1 & 1.68
        & 0.63 & 0.50 & 15.8 & 0.56
        & 0.26 & 0.04 & 16.7 & 0.83 \\

        \textit{w/o} Visual Memory
        & 0.37 & 0.25 & 32.6 & 1.41
        & 0.64 & 0.56 & 17.1 & 0.56
        & 0.33 & \textbf{0.23} & 24.1 & 1.01 \\
        \bottomrule
    \end{tabular}%
    }
\end{table*}

\subsection{Direct Retrieval with Query Rewriting}
\label{sec:supp_query_rewriting}

To investigate whether query rewriting can improve direct retrieval, we employ GPT-6.1 Sol to rewrite each investigative query into a retrieval-oriented description.
The model is provided with the original query, optional reference image, and task background information, without accessing the surveillance recordings.
Following the direct retrieval setting in the main paper, we evaluate two person-specific ReID models and four general-purpose embedding models under both text-only and text-image settings.
We report Moment R@10 to measure whether the top ten retrieved results contain a valid target occurrence within the annotated answer intervals.

From the results in Table~\ref{tab:query_rewriting}, one could have the following observations.
i) Query rewriting consistently improves text-only retrieval across all applicable models.
For instance, the Moment R@10 of Qwen3-VL-Embedding-2B increases from 0.07 to 0.17.
Such improvements may partly benefit from additional visual information extracted from reference images during rewriting.
ii) In contrast, query rewriting yields mixed results under the text-image setting.
While FAFA and Qwen3-VL-Embedding-2B benefit from rewritten queries, the remaining models exhibit performance degradation.
This suggests that query rewriting does not consistently improve retrieval when reference images are already available, as rewritten descriptions may introduce textual biases that interfere with visual matching.
iii) Despite these improvements, direct retrieval remains insufficient, achieving at most 0.18 Moment R@10.
This is because Investigative ReID requires discovering intermediate clues and associating scattered visual observations to identify target occurrences, which cannot be reliably accomplished through direct semantic matching alone.

\subsection{Comparison with Agent Baselines}
\label{sec:supp_agent_baselines}

To evaluate the effectiveness of TVH, we compare it with two representative agent baselines using GPT-6.1 Sol and Qwen3.8-27B.
Specifically, i) \textit{Codex} provides a general-purpose execution environment equipped with tools such as FFmpeg, allowing agents to directly explore and inspect original surveillance videos.
ii) \textit{Codex + Captions} further enables text-centered investigation through structured video descriptions generated offline by Qwen3.8-27B.
We construct detailed captions covering scenes, events, and individuals for all 1,552 videos, consuming 77.66M tokens in total.
Since the surveillance recordings originate from the publicly available MEVA dataset, we disable external web search in Codex to prevent agents from obtaining information beyond the provided video gallery.
For fair comparison, all approaches follow the same model configurations and 40-turn interaction budget as the main experiments.
Notably, the reported token consumption only includes online agent execution, excluding offline caption generation.

From the results in Table~\ref{tab:agent_baselines}, one could have the following observations.
i) \textbf{Investigative performance depends on both the base model and the execution environment.}
While GPT-6.1 Sol consistently outperforms Qwen3.8-27B, the latter achieves a substantial HR improvement from 0.10 with Codex to 0.35 with TVH, highlighting the importance of a suitable execution environment for exploring large-scale surveillance recordings.
ii) \textbf{Textual video descriptions facilitate clue exploration but incur considerable preprocessing costs.}
Compared with Codex, adding captions improves HR from 0.51 to 0.67 for GPT-6.1 Sol and from 0.10 to 0.27 for Qwen3.8-27B.
However, these improvements rely on detailed descriptions generated in advance for the entire video gallery, requiring substantial offline computation and token consumption.
iii) \textbf{TVH achieves a better balance between investigative performance and execution efficiency.}
For GPT-6.1 Sol, TVH achieves comparable accuracy to Codex + Captions while requiring only about one-third of the online tokens, without the need for offline caption generation.
For Qwen3.8-27B, TVH further improves HR from 0.27 to 0.35 while substantially reducing both interaction turns and token consumption.
These results suggest that hierarchical visual exploration provides a promising direction for effective and efficient autonomous investigation.

\subsection{Additional Ablation Study}
\label{sec:supp_additional_ablation}

To further validate the effectiveness of TVH, we extend the ablation studies in the main paper to GPT-6.1 Sol and Qwen3.8-27B.
From the results in Table~\ref{tab:supp_ablation}, one could have the following observations.
i) \textbf{Hierarchical visual indexing is essential for effective and efficient clue exploration.}
Removing the hierarchical index substantially reduces HR across all three models while increasing interaction turns and token consumption, demonstrating its consistent benefits across different agents.
ii) \textbf{Different categories of agent tools provide complementary support for autonomous investigation.}
Removing environment exploration or targeted retrieval generally reduces HR, while removing detail observation leads to a more pronounced decline in LS.
Notably, without detail observation, the LS of Qwen3.8-27B drops from 0.21 to 0.04, compared with 0.58 to 0.50 for GPT-6.1 Sol.
This contrast suggests that appropriate tool design is particularly beneficial for weaker models, helping compensate for their limited fine-grained visual perception capabilities.
iii) \textbf{Visual memory supports long-horizon clue management.}
Removing visual memory consistently reduces HR across all three models, highlighting the importance of retaining historical observations throughout long-horizon investigations.

\subsection{Termination Behavior Analysis}
\label{sec:supp_failure_analysis}

\begin{figure}
    \centering
    \includegraphics[width=\linewidth]{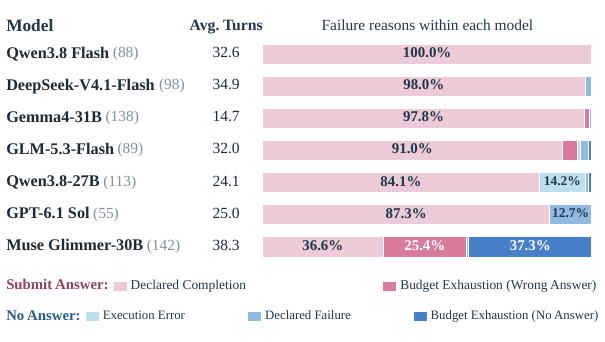}
    \caption{\textbf{Termination outcomes within each model.}
    The stacked bars show the distribution of termination outcomes among failed investigations, with pink and blue indicating incorrect submissions and no-answer outcomes, respectively.
    Numbers in parentheses indicate the number of failed cases, while Avg. Turns reports their average interaction turns.
    Percentages are normalized within each model.}
    \label{fig:supp_failure}
\end{figure}

To better understand how different MLLM agents handle unsuccessful investigations, we analyze their termination outcomes and interaction turns in Fig.~\ref{fig:supp_failure}.
The results reveal four distinct decision tendencies.
i) \textit{Hasty.}
Gemma4-31B averages only 14.7 turns in failed investigations, with 97.8\% ending in incorrect submissions, suggesting a tendency to make premature decisions.
ii) \textit{Determined.}
Qwen3.8 Flash, DeepSeek-V4.1-Flash-1017, and GLM-5.3-Flash average 32.0--34.9 turns, with over 90\% of their failures ending in voluntary incorrect submissions.
These models tend to persist in their investigations and submit an answer rather than give up.
iii) \textit{Indecisive.}
Muse Glimmer-30B averages 38.3 turns, with 62.7\% of its failures exhausting the interaction budget, including 37.3\% without a final answer, indicating difficulty in reaching a conclusive decision.
iv) \textit{Cautious.}
GPT-6.1 Sol shows a more cautious termination tendency, as all of its no-answer cases result from actively declaring failure rather than exhausting the interaction budget.

\section{Case Study}
\label{sec:case_study}

\begin{figure*}[t]
    \centering
    \includegraphics[width=0.7\linewidth]{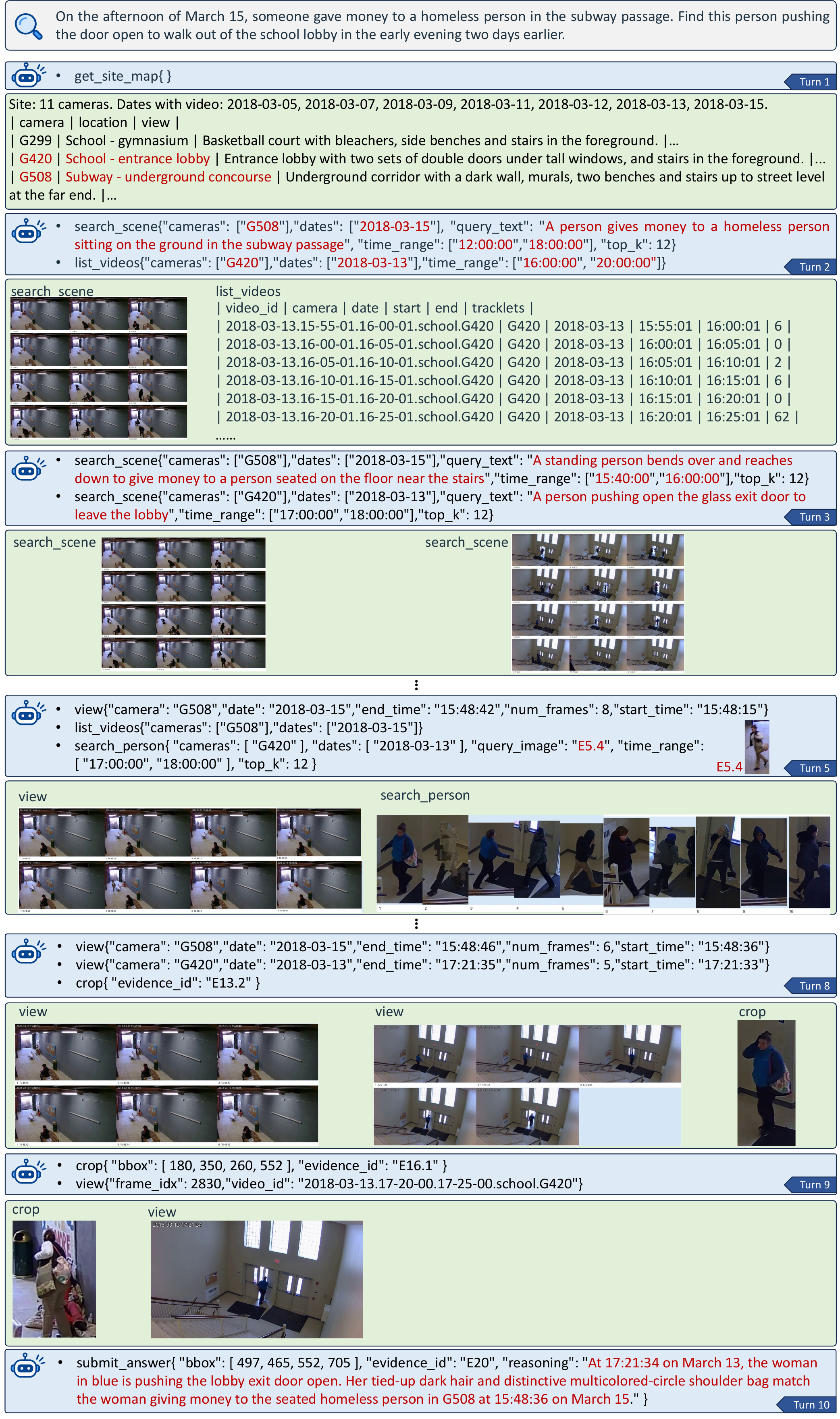}
    \caption{\textbf{Case study of a successful investigation by GPT-6.1 Sol.}
    Blue boxes indicate agent-initiated tool calls, while green boxes show the corresponding results.
    Intermediate exploration steps are omitted due to space limitations.}
    \label{fig:case_study}
\end{figure*}

In this section, we present a successful case of GPT-6.1 Sol to analyze how an MLLM agent conducts autonomous visual investigation in CLUE-ReID.
To be specific, as shown in Fig.~\ref{fig:case_study}, the query requires identifying a person associated with two events occurring at different locations and times, without directly specifying the target appearance.
To solve this task, the agent must first discover the relevant events and then establish the identity association across different observations.
During the investigation, GPT-6.1 Sol explores both locations in parallel, progressively narrowing the search scope through scene retrieval, person retrieval, and detailed visual inspection.
Despite substantial clothing differences, the agent successfully identifies the same individual through a distinctive multicolored-circle shoulder bag and localizes the target within ten interaction turns.
This case demonstrates that successful investigation involves not only locating relevant events across extensive surveillance recordings, but also associating individuals across different observations through fine-grained visual details, highlighting the investigative capabilities evaluated by CLUE-ReID.

\section{Limitations}
\label{sec:limitations}

CLUE-ReID comprises 150 investigative queries across three representative task types. 
While modest in scale compared to conventional person ReID datasets, this size is substantial for complex visual agent benchmarks, aligning closely with DISBench (122 queries)~\cite{disbench}, AgentVidBench (100 questions)~\cite{agentvidbench}, and AgentVista (209 tasks)~\cite{vista}.
Expanding CLUE-ReID faces two main challenges.
First, meaningful events and interpersonal interactions are relatively sparse in surveillance recordings, as many individuals simply pass through scenes without engaging in relevant activities.
Second, constructing reliable investigative queries requires establishing identity and event associations across numerous recordings, followed by careful human verification to resolve ambiguities and ensure accurate ground-truth annotations.
We therefore prioritize annotation reliability and investigative complexity over benchmark scale.
Future work could explore more efficient annotation procedures to expand the benchmark while maintaining data quality.

\section{Ethical Considerations}
\label{sec:ethical_considerations}

CLUE-ReID is constructed from the publicly available MEVA dataset, which contains surveillance-style recordings of actors performing scripted and spontaneous activities.
The original MEVA data collection underwent Institutional Review Board (IRB) oversight, with informed consent obtained from the participating actors.
The dataset is publicly released under the CC BY 4.0 license.
Our benchmark builds upon these existing recordings through additional identity, event, and investigative query annotations without collecting new surveillance footage.
Besides, CLUE-ReID is designed to advance research on autonomous visual investigation, with potential applications in public safety, missing-person search, and incident investigation.
By providing a controlled benchmark for evaluating investigative agents, CLUE-ReID aims to facilitate the development of more capable and reliable person search systems.
Given the privacy-sensitive nature of person re-identification, practical deployment should follow applicable privacy regulations and incorporate appropriate human oversight.

\end{document}